%% file: arxiv.tex
\documentclass{article} 
\usepackage{iclr2027_conference,times}

\usepackage{amsmath}
\usepackage{amssymb}
\usepackage{graphicx}
\usepackage{wrapfig}
\usepackage{booktabs}
\usepackage{longtable}
\usepackage{enumitem}
\usepackage{capt-of}
\usepackage{placeins}
\usepackage{xcolor}
\usepackage{float}

\input{math_commands.tex}

\makeatletter
\renewcommand{\@maketitle}{\vbox{\hsize\textwidth
  {\LARGE\sc \@title\par}
  \def\And{\end{tabular}\hfil\linebreak[0]\hfil
    \begin{tabular}[t]{l}\bf\rule{\z@}{24pt}\ignorespaces}%
  \def\AND{\end{tabular}\hfil\linebreak[4]\hfil
    \begin{tabular}[t]{l}\bf\rule{\z@}{5pt}\ignorespaces}%
  \ificlrfinal
    \lhead{arXiv preprint}
    \begin{tabular}[t]{l}\bf\rule{\z@}{24pt}\@author\end{tabular}%
  \else
    \lhead{Under review as a conference paper at ICLR 2027}
    \begin{tabular}[t]{l}\bf\rule{\z@}{24pt}Anonymous authors\\Paper under double-blind review\end{tabular}%
  \fi
  \vskip 0.3in minus 0.1in}}
\makeatother

\usepackage{hyperref}
\usepackage{url}

\title{vfom-gs: volumetric fourier opacity maps for relightable gaussian smoke reconstruction}

\author{%
Youchen Xie$^{1}$,
Yuefan Shen$^{2}$,
Kui Wu$^{2}$,
Chen Li$^{3}$,
\AND
Chenhui Li$^{1}$,
Changbo Wang$^{1}$,
Jiancong Huang$^{2}$
\\
$^{1}$East China Normal University
\quad
$^{2}$LIGHTSPEED
\quad
$^{3}$Tianjin University of Technology
}

\iclrfinalcopy 
\begin{document}

\maketitle

\begin{figure}[H]
\centering
\includegraphics[width=\linewidth]{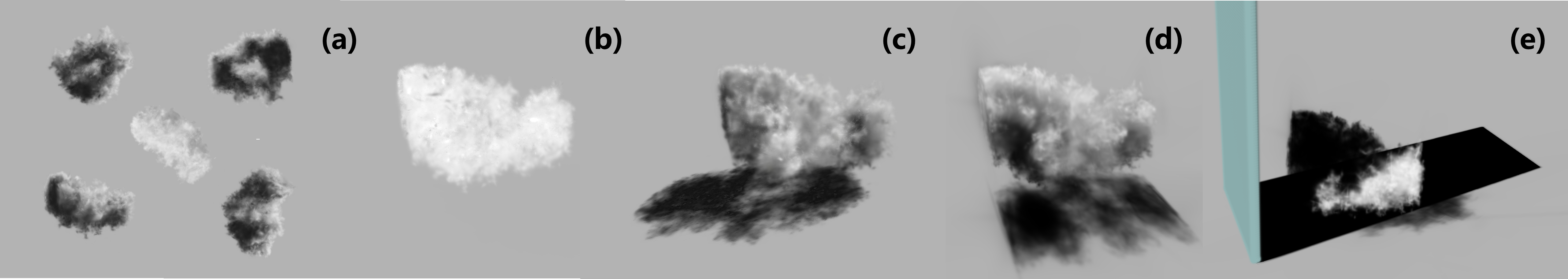}
\vspace{-1em}
\caption{VFOM-GS reconstructs dynamic smoke from synthetic multi-view
images (a), disentangling lighted smoke without shadow (b), preserving self-shadowing and supporting relighting within a surrounding
scene (c-d). The reconstructed medium can both cast and receive shadows (e).}
\label{fig:teaser}
\end{figure}

\begin{abstract}
Reconstructing dynamic smoke from rendered multi-view videos requires recovering fine-scale geometry while accounting for self-shadowing. Although volumetric Gaussian reconstruction has advanced view synthesis, approaches focused on camera-side transmittance neglect light-side attenuation, baking shadows into primitive colors and limiting relighting.
We present VFOM-GS, a shadow-aware 4D Gaussian reconstruction framework that explicitly couples self-shadow formation to the reconstructed density field.
Our Volumetric Fourier Opacity Map (VFOM) encodes analytic Gaussian ray profiles in a compact Fourier basis to estimate light-side transmittance.
Additionally, the proposed Per-Pixel Depth Normalization (PDN) fits the encoding interval to each light ray's local depth range, improving effective depth resolution.
To enable gradient-based optimization of Gaussian parameters, we make both the light and camera passes of our VFOM-based rendering pipeline differentiable. This pipeline models attenuation separately from color while retaining efficient Gaussian rasterization.
 {Experimental results on several datasets show that VFOM-GS 
combines efficient real-time rendering with superior quality on dense-view 
synthetic data and competitive quality on sparse-view real captures. The project will be available at https://xieyouchen.github.io/vfom-gs/}
\end{abstract}

\section{Introduction}
\label{sec:intro}

Smoke and other volumetric effects play an important role in visual effects 
production. However, realistic rendering of these effects with conventional volume 
rendering is computationally expensive, often requiring extensive sampling to 
evaluate light transport through the medium. This motivates reconstructing compact 
representations from rendered multi-view images, 
enabling  {efficient real-time rendering for applications 
such as games and AR/VR} while preserving visual quality.

Despite advances in novel-view synthesis, Gaussian reconstruction methods
such as 3DGS~\citep{kerbl20233dgs} that model only camera-side transmittance
lack an explicit description of light-side
attenuation and therefore cannot explicitly account for volumetric self-shadowing.
Dynamic methods such as 4D-GS~\citep{wu20244dgs} and
STGS~\citep{li2024spacetime} fit evolving appearance, but can bake shadows into
primitive colors. Representative Gaussian relighting
methods~\citep{liang2024gsir,gao2024relightable3dgs} introduce surface normals and
BRDFs, yet surface shading alone does not capture cumulative extinction inside
smoke. Moreover, smoke motion changes light-path occlusion even under fixed
illumination, increasing the burden on color fitting. Without an explicit
volumetric shadow model, reconstructions may reproduce training appearance
while producing inconsistent shading under novel lighting.

To connect Gaussian primitives with volumetric shadows, their density and
spatial extent must determine the optical thickness accumulated along light
rays. Vol3DGS~\citep{vol3dgs2024} provides analytic Gaussian integration for
camera-side transmittance, offering a basis for extending the same density
representation to light-side attenuation. Fourier opacity mapping
(FOM)~\citep{jansen2010fourier} offers a compact encoding of this attenuation,
but its thin-event formulation can exhibit Gibbs-type ringing at finite order.
During reconstruction, these approximation errors can perturb density and
geometry gradients, encouraging the model to compensate for numerical artifacts
rather than the observed occlusion. A shared depth interval further limits
resolution when the medium occupies only a small part of a light ray's range.
An effective formulation should therefore encode finite Gaussian depth profiles
and adapt the encoding interval to the local medium, coupling volumetric shadow
evaluation to reconstruction without relying on color to explain attenuation.

We propose \textbf{VFOM-GS}, which augments the volumetric density field
represented by Vol3DGS with a frequency-domain approximation of light-side
transmittance. Specifically, a \emph{volumetric Fourier opacity map} (VFOM)
encodes the ray-restricted density in a truncated Fourier basis. Integrating
this representation yields the cumulative optical depth used to evaluate
self-shadows. Each Gaussian contributes its analytic ray-space optical
thickness, which is linear in its density parameter $\kappa$ and depends on
its extent $\ell$ along the ray. The finite Gaussian profile is encoded by
its spectral envelope $\Lambda_{m,k}$ within the light-pass/camera-pass
organization of Fourier opacity mapping. We further introduce
\emph{per-pixel depth normalization (PDN)} to adapt the
Fourier interval to the local density distribution along each light ray.
This reduces unused depth range compared with shared global normalization.
 {Our experiments demonstrate improved rendering efficiency alongside
superior reconstruction quality on dense-view synthetic benchmarks and
competitive results on sparse-view real captures.}
Our contributions are:
\begin{itemize}[leftmargin=*]
\item \textbf{A Volumetric Fourier Opacity Representation.} 
We derive Fourier coefficients from analytic Gaussian ray profiles, 
coupling light-side optical depth to the same volumetric density field 
used for camera-side rendering.

\item \textbf{Per-Pixel Depth Normalization.} 
We fit the Fourier encoding interval to each light ray's local density distribution, 
improving effective depth resolution and reducing artifacts associated
 with shared global bounds.

\item \textbf{Differentiable Gaussian Smoke Reconstruction.} 
We differentiate both rendering passes to optimize Gaussian density and 
geometry with shadow supervision, improving novel-view reconstruction over the
 evaluated baselines and enabling dynamic relighting with fine-scale smoke detail.
\end{itemize}

\section{Related Work}
\label{sec:related}

\paragraph{Dynamic Gaussian and smoke reconstruction.}
3DGS~\citep{kerbl20233dgs} and dynamic extensions including
4D-GS~\citep{wu20244dgs}, Spacetime Gaussian Feature
Splatting~\citep{li2024spacetime} and Deformable 3D
Gaussians~\citep{yang2024deformable3dgs} fit time-varying geometry and appearance
for novel-view synthesis. 
For smoke, PICT \cite {chu2024pict}, FluidGS \cite {xie2025fluid} and LagrangianSplats \cite {tao2026lagrangian} incorporate physical or transport priors to constrain reconstruction, while other interesting works including NeuSmoke \cite {qiu2024neusmoke} and FluidNexus \cite {gao2025fluidnexus} adopt different reconstruction paradigms.
Our focus is complementary: explicit self-shadow modeling reduces the need to
encode changing illumination in Gaussian colors, followed by color-frozen
refinement of high-frequency smoke.

\paragraph{Volumetric reconstruction and inverse rendering.}
Volume-rendering models~\citep{kajiya1984volumetric,max1995optical} describe
attenuation through participating media; NeRF~\citep{mildenhall2020nerf} and
Neural Volumes~\citep{lombardi2019neuralvolumes} learn renderable fields from
images. Vol3DGS~\citep{vol3dgs2024} provides analytic Gaussian line integrals
for camera-side volumetric compositing, which we extend to light-side
attenuation.  {3DGEER~\citep{huang20263dgeer3dgaussianrendering} targets exact
projection geometry but retains compositing approximations;
EVER~\citep{mai2025everexactvolumetricellipsoid} exactly integrates emission--absorption for
constant-density ellipsoids.} Inverse-rendering methods such as NeRD~\citep{boss2021nerd},
NeILF~\citep{yao2022neilf} and TensoIR~\citep{jin2024tensoir}, as well as
Gaussian methods GS-IR~\citep{liang2024gsir} and Relightable 3D
Gaussians~\citep{gao2024relightable3dgs}, separate material and illumination
primarily for surface appearance. VFOM-GS instead models density-dependent
self-shadowing inside dynamic smoke.

\paragraph{Compact transmittance representations.}
Deep shadow maps~\citep{lokovic2000deep} represent transmittance along light
rays, while moment-based methods~\citep{peters2015moment} provide compact
visibility estimates. Fourier opacity mapping~\citep{jansen2010fourier}
reconstructs cumulative optical depth from additive Fourier coefficients.
VFOM derives these coefficients from finite Gaussian ray profiles and uses PDN
to fit the encoding interval per light pixel, coupling shadow evaluation to
the volumetric reconstruction.

\section{Method}
\label{sec:method}
\begin{figure}[!t]
\begin{center}
\includegraphics[width=\linewidth]{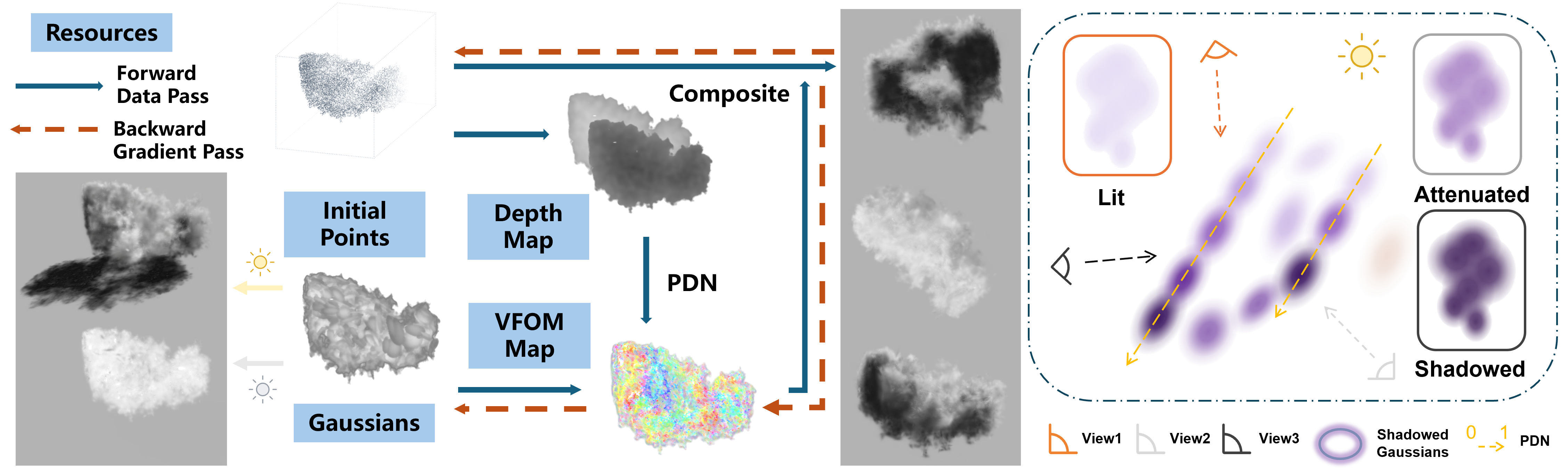}
\end{center}
\caption{VFOM-GS pipeline: the light pass encodes volumetric attenuation using
VFOM and PDN, and the camera pass queries it for self-shadowed rendering.}
\label{fig:pipeline}
\end{figure}

We reconstruct a time-varying Gaussian medium from rendered multi-view images. At each time step, Gaussian centers, covariances, and extinction amplitudes define a shared density field. As shown in Figure~\ref{fig:pipeline}, rendering proceeds in two distinct passes over this field: a light pass that projects the medium into light space and fits a per-ray Fourier representation under PDN, and a camera pass that queries light-side transmittance to modulate Gaussian color contributions before volumetric compositing. VFOM defines the encoded ray profile, while PDN determines its local depth interval. Implementation details and notation are summarized in Appendices~\ref{app:notation} and~\ref{app:training}.

\subsection{Preliminaries}
\label{sec:prelim}

\paragraph{Fourier opacity map.}
The Fourier Opacity Map was introduced by \citet{jansen2010fourier} as a
screen-space approximation to the cumulative optical depth function along a ray.
Each occluder contributes a weighted Fourier basis evaluated at its normalized
depth; per-pixel integration gives a Fourier series approximation of the ray
transmittance. Concretely, treating the occluders as Dirac delta extinction
events at normalized depths $d_i$, we accumulate cosine/sine coefficients
$a'_m,b'_m$ and the DC coefficient $a'_0=\sum_i\omega_i^{\text{legacy}}$.
Here $\alpha_i$ is legacy screen-space opacity, and $\omega_i^{\text{legacy}}$
is its Fourier deposit weight:
\begin{equation}
\begin{aligned}
a'_m&=\sum_i\omega_i^{\text{legacy}}\cos(2\pi m d_i),\qquad
b'_m=\sum_i\omega_i^{\text{legacy}}\sin(2\pi m d_i),\\
\omega_i^{\text{legacy}}&=2\tau_i^{\text{screen}}=-2\ln(1-\alpha_i).
\end{aligned}
\label{eq:fom_coeff}
\end{equation}
where the last equality is the choice made by classical FOM: a screen-space
surrogate of the per-occluder optical thickness
$\tau_i^{\text{screen}}=-\ln(1-\alpha_i)$, deposited as $\omega=2\tau$ to match
the reconstruction convention below (full derivation in
Appendix~\ref{app:fom}). The cumulative optical
depth up to normalized depth $d$ is reconstructed with $K$ harmonics as
\begin{equation}
\tau(d)=\int_{0}^{d}\!\sigma_{\vp}(u)\,du
\;\approx\;
\frac{a'_0}{2}d
+ \sum_{m=1}^{K} \frac{a'_m}{2\pi m}\sin(2\pi m d)
+ \sum_{m=1}^{K} \frac{b'_m}{2\pi m}\bigl(1-\cos(2\pi m d)\bigr).
\label{eq:fom_reconstruct}
\end{equation}
Here $\sigma_{\vp}$ is optical-depth density per unit normalized depth, and
$T(d)=\exp(-\tau(d))$. VFOM retains this integration operator but derives its
coefficients from finite-width volumetric Gaussians rather than Dirac events.

\paragraph{Volumetric opacity.}
The 3DGS screen-space weight $\hat o_i=o_i k_i^{2D}(\vp)$ combines a learned
opacity $o_i$ with a dimensionless projected Gaussian footprint $k_i^{2D}$ at
pixel $\vp$. It cannot by itself define physical extinction per unit ray length
as required by radiative transfer~\citep{kajiya1984volumetric}.
Vol3DGS~\citep{vol3dgs2024} closes this gap by reinterpreting each Gaussian as
a piece of participating medium with volumetric density field
\begin{equation}
\sigma(\vx) \;=\; \sum_k \kappa_{k}\,\mathcal{G}_{3D}\!\bigl(\vx;\vmu_k,\Sigma_k\bigr),
\label{eq:vol_density}
\end{equation}
where $\mathcal G_{3D}(\vx;\vmu_k,\Sigma_k)
=\exp[-\tfrac12(\vx-\vmu_k)^\top\Sigma_k^{-1}(\vx-\vmu_k)]$ is a
unit-peak Gaussian and $\kappa_k$ is its extinction amplitude, in inverse
world-length units. The bounded parameter $o_k$ and principal scales
parameterize $\kappa_k$ (Appendix~\ref{app:impl}); in the volumetric formulation
used here, camera opacity is derived from optical thickness, not identified
with $o_k$.
For a ray $\vr_{\vp}(z)=\mathbf o_{\vp}+z\mathbf v$ with unit direction
$\mathbf v$, the full-line optical thickness is
\begin{equation}
\tau_k=\int_{-\infty}^{\infty}\kappa_k
\mathcal G_{3D}(\vr_{\vp}(z);\vmu_k,\Sigma_k)\,dz
=\sqrt{2\pi}\,\kappa_k\,\ell_k\,G_{p,k},
\label{eq:vol3dgs_tau}
\end{equation}
where $\ell_k=(\mathbf v^\top\Sigma_k^{-1}\mathbf v)^{-1/2}$ is the
standard deviation of the Gaussian restricted to the ray, in world-length
units, and $G_{p,k}$ is its peak on that ray. Appendix~\ref{app:ray_geometry}
derives the ray-dependent peak depth $z_k$ and distinguishes this restriction
from a marginal projection. Both camera and light rays use this convention.

\subsection{Volumetric Fourier Opacity Map (VFOM)}\label{sec:vfosm}

\paragraph{Analytic volumetric omega.}
Instead of the screen-space surrogate $\omega_i^{\text{legacy}}$ of
Equation~\ref{eq:fom_coeff}, we define the per-Gaussian scalar
$\omega_k^{\text{vol}}$ deposited into the Fourier basis along the light
ray,
\begin{equation}
\omega_k^{\text{vol}} \;=\; 2\tau_k \;=\; 2\sqrt{2\pi}\,\kappa_k\,\ell_k\,G_{p,k},
\label{eq:omega_vol}
\end{equation}
using the physical ray thickness $\ell_k$ and peak $G_{p,k}$ defined in
Section~\ref{sec:prelim}; no NDC scale factor enters this optical-depth mass.

\paragraph{Volumetric Fourier basis.}
VFOM encodes each Gaussian's finite depth profile rather than a Dirac event.
Let $D:z\mapsto d\in[0,1]$ be an affine map from world-length ray depth to
normalized depth, with $\nu=D'(z)>0$, and let $d_k=D(z_k)$ denote the
normalized peak of its ray profile. The Gaussian Fourier transform yields
(Appendix~\ref{app:density_derivation})
\begin{equation}
F_0 \;=\; \sum_k \omega_k^{\text{vol}},
\quad
F^{\cos}_m \;=\; \sum_k \omega_k^{\text{vol}}\,\Lambda_{m,k}\cos(2\pi m d_k),
\quad
F^{\sin}_m \;=\; \sum_k \omega_k^{\text{vol}}\,\Lambda_{m,k}\sin(2\pi m d_k),
\label{eq:vfom_coeff_main}
\end{equation}
for $m = 1,\dots,K$, where
\begin{equation}
\Lambda_{m,k} \;=\; \exp\!\bigl(-2\pi^{2} m^{2}\,\nu^{2}\,\ell_{k}^{2}\bigr)
\;\in\;(0,1]
\label{eq:lowpass_main}
\end{equation}
is the spectral envelope of its Gaussian depth profile. Throughout this paper,
VFOM denotes Equations~\ref{eq:vfom_coeff_main}--\ref{eq:lowpass_main}, including
this envelope in every harmonic. The finite-order representation uses the
periodic extension described in Appendix~\ref{app:density_derivation}.

\paragraph{Optical-depth reconstruction.}
Given the coefficients $\{F_0, F^{\cos}_m, F^{\sin}_m\}_{m=1}^{K}$ deposited by
Equation~\ref{eq:vfom_coeff_main}, the receiver first reconstructs the
phase-coordinate density along light pixel $\vp$ using the standard FOM
truncated series~\citep{jansen2010fourier}:
\begin{equation}
\hat{\sigma}_{\vp}(d)
=\frac{F_0}{2}+\sum_{m=1}^{K}
\Bigl[F^{\cos}_m\cos(2\pi m d)+F^{\sin}_m\sin(2\pi m d)\Bigr].
\label{eq:vfom_density_reconstruct}
\end{equation}
Here $\sigma_{\vp}$ denotes the ray-restricted density in phase coordinates
(Equation~\ref{eq:ray_density}), and $\hat\sigma_{\vp}$ denotes its
reconstruction. Cumulative optical depth is
$\tau(d)=\int_0^d\sigma_{\vp}(u)\,du$, with the pixel subscript suppressed.
Integrating the reconstructed density yields its estimate at $d\in[0,1]$:
\begin{equation}
\begin{aligned}
\hat{\tau}(d)&=\int_0^d\hat\sigma_{\vp}(u)\,du\\
&=\frac{F_0}{2}\,d
+\sum_{m=1}^{K}\frac{1}{2\pi m}
\Bigl[\sin(2\pi m d)\,F^{\cos}_m + \bigl(1-\cos(2\pi m d)\bigr)F^{\sin}_m\Bigr],
\end{aligned}
\label{eq:vfom_reconstruct}
\end{equation}
which estimates $\int_{z_{\min}}^{D^{-1}(d)}\sigma(\vr_{\vp}(z))\,dz$, up to
Fourier truncation and periodic-boundary error. The resulting transmittance is
continuous but need not be monotone.  {Unless otherwise stated, we use $K=7$,}
with $2K+1=15$ Fourier coefficients per light pixel: one DC coefficient and
seven cosine--sine pairs.  {Section~\ref{sec:ablation_explosion} uses $K=3$;
Appendix~\ref{sec:fourier_accuracy} compares $K=3,7,11$.}

The shadow transmittance at a
receiver depth $d$ follows Beer--Lambert,
\begin{equation}
\hat{T}(d) \;=\; \exp\!\bigl(-\max(\hat{\tau}(d),\,0)\bigr),
\label{eq:vfom_transmittance}
\end{equation}
where the clamp prevents negative optical-depth estimates caused by residual
Fourier truncation error.

\begin{figure}[!t]
\centering
\includegraphics[width=\linewidth]{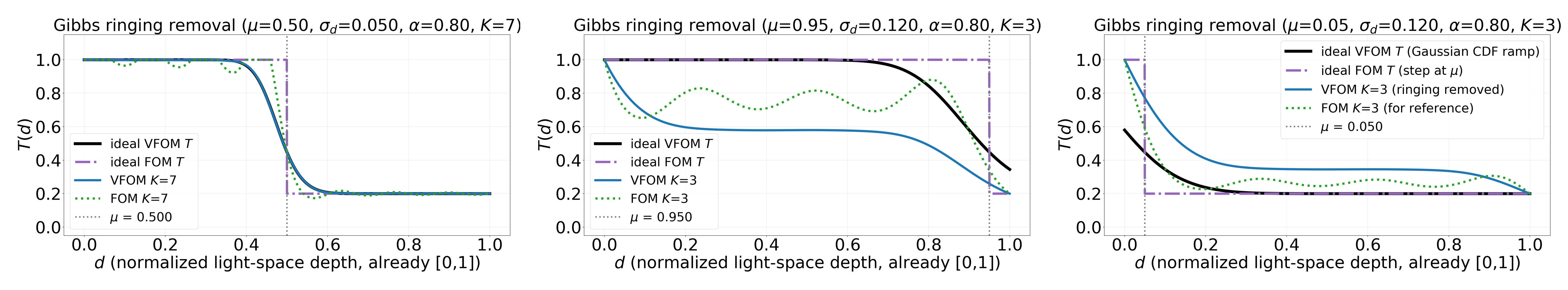}
\caption{Single-occluder transmittance reconstruction with VFOM and legacy FOM
at $K=7$: (a) target curves and Fourier reconstructions; (b--c) sensitivity to
the occluder's position within the depth interval.}
\label{fig:gibbs}
\end{figure}
\paragraph{Curve-level comparison with legacy FOM.}
In Figure~\ref{fig:gibbs}, $\mu$ denotes normalized depth position,
$\sigma_d$ the Gaussian thickness along the normalized light-ray coordinate,
$\alpha$ the illustrated extinction coefficient, and $K=7$ the Fourier order;
this figure-specific $\alpha$ is not the compositing opacity $\alpha_i$.
Panel (a) compares the targets and reconstructions at fixed $\mu$: encoding
the finite Gaussian profile reduces the ringing visible around the legacy
step target. Panels (b--c) place the occluder near opposite ends of the
interval, illustrating how its position affects the reconstructed curve.
These panels distinguish the benefit of encoding finite thickness from the
remaining sensitivity to interval boundaries.

\subsection{Per-Pixel Depth Normalization (PDN)}
\label{sec:pdn}
A shared depth interval wastes Fourier resolution when the light frustum is
much larger than the smoke or when different rays cross very different depth
ranges. PDN instead fits an interval to the contributing Gaussian profiles of
each light pixel and uses it consistently for encoding and querying:
\begin{equation}
D(z) \;=\; \frac{z - z_{\min}}{z_r},\qquad
z_r = z_{\max} - z_{\min},\qquad
d_k = D(z_k),
\label{eq:phase}
\end{equation}
where $z_{\min}$ and $z_{\max}$ are per-pixel bounds in world-length depth,
with $z_r>0$. Thus $\nu=1/z_r$ and the normalized Gaussian width is
$s_k=\ell_k/z_r$ (Appendix~\ref{app:lowpass}). Applying the same affine
coordinate change to depths, bounds and widths leaves normalized profiles
unchanged; the physical $\ell_k$ and optical mass $\tau_k$ do not depend on
NDC scaling. This improves use of the finite Fourier basis. The fitted bounds
include the Gaussian depth extent and maintain a positive interval width
(Appendix~\ref{app:density_derivation}).

\subsection{Camera-pass compositing.}
Each Gaussian $i$ is projected into the light frustum to obtain its
light-pixel index and light depth $z_i$, normalized with the \emph{same}
per-pixel map $D$ that the light pass stored, giving $d_i = D(z_i)$. On the
camera side we adopt the discrete volumetric integration of
Vol3DGS~\citep{vol3dgs2024}, which composites the same participating-medium
density field of Equation~\ref{eq:vol_density} along the pixel ray after
depth-sorting the intersecting Gaussians, rather than the heuristic
screen-space alpha blending of 3DGS. Our shadow
transmittance $\hat T(d_i)$ enters as an additional multiplicative attenuation
on each Gaussian's outgoing radiance,
\begin{equation}
C(\vp) \;=\; \sum_{i=1}^{N}
\underbrace{\hat T(d_i)}_{\text{shadow (ours)}}\;
T_{i-1}\,\alpha_i\,c_i,
\qquad
T_{i-1} \;=\; \prod_{j=1}^{i-1}\!\bigl(1-\alpha_j\bigr),
\qquad
\alpha_i \;=\; 1 - \exp\!\bigl(-\tau_i\bigr),
\label{eq:vfom_color}
\end{equation}
where $\tau_i=\sqrt{2\pi}\kappa_i\ell_iG_{p,i}$ is evaluated on the camera
ray and $N$ counts the composited Gaussians. Thus $\alpha_i$ is derived from the
same density model as light-side attenuation, while $o_i$ only parameterizes
$\kappa_i$. The prefix product gives camera-side transmittance in this
discrete compositing model. The term $c_i$ contains the unshadowed colour 
contribution and, for a fixed
light, its intensity; $\hat T(d_i)$ supplies geometry-dependent attenuation.
This is a direct-light shadow model rather than a full multiple-scattering
solution. Receiver bias and interval clamping are specified in
Appendix~\ref{app:phase_scale}.

\section{Experiments}

\label{sec:exp}

Our goal is to reconstruct compact, relightable smoke from synthetic
multi-view renderings, reducing rendering and storage costs in real-time engines and
other digital production tools. We evaluate reconstruction fidelity, relighting,
environmental interaction, PDN stability, and the in-engine cost of the resulting
visual proxies.

\paragraph{Datasets.}
 {We construct dense-view synthetic benchmarks from rendered images.} 
The \textbf{ScalarPurple Dataset}
is generated by path tracing smoke and its shadows in Blender under a single
directional light, using a density field inferred from real captures in
ScalarFlow~\citep{eckert2019scalarflow}.  {We render ScalarPurple from 10 cameras at an image resolution of $270\times270$ pixels.}
It evaluates reconstruction from synthetically rendered RGB images, not directly from real-capture RGB footage.
\textbf{GasWall} and \textbf{Explosion} are smoke sequences generated using Niagara fluid simulations rendered
in Unreal Engine~5.8  {from 20 cameras per sequence at an image resolution of $630\times480$ pixels}, used to evaluate high-frequency reconstruction,
relighting and runtime cost. A separate procedural \textbf{sandglass} model
isolates the numerical stability of PDN shadow computation.
 {Section~\ref{sec:real_captures} separately evaluates sparse-view reconstruction
from original ScalarFlow RGB captures acquired by five cameras.}

\paragraph{Training and evaluation.}
 {We distinguish two training settings: the \emph{reconstruction setting}
(Sections~\ref{sec:quality}, \ref{sec:real_captures}, \ref{sec:ablation_explosion}
and~\ref{sec:interaction}), which uses only multi-view images, without
additional shadow-free supervision, for fair comparisons with other reconstruction methods;
and the \emph{gaming setting} (Sections~\ref{sec:relighting} and~\ref{sec:performance}),
which optionally augments shadowed images with shadow-free renderings from available
source assets for two-stage fitting to improve shadow stability and lighting consistency in games.
In Sections~\ref{sec:quality}, \ref{sec:relighting}, \ref{sec:real_captures} and~\ref{sec:ablation_explosion},
we evaluate image quality against ground truth using PSNR, SSIM, and LPIPS.}

\subsection{Smoke Reconstruction Quality}
\label{sec:quality}

\begin{figure}[!t]
\centering
\includegraphics[width=\linewidth]{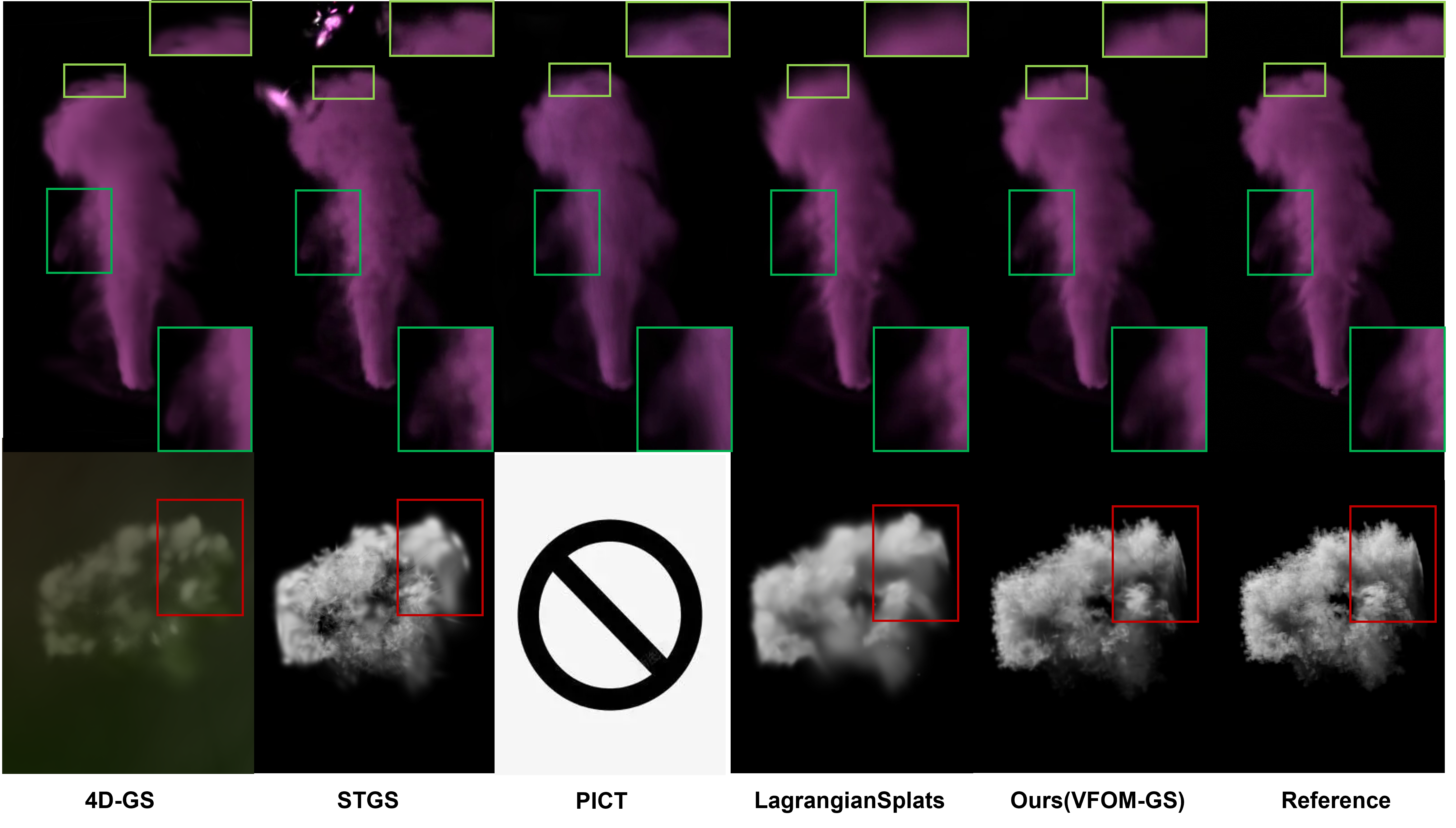}
\caption{Qualitative comparison with state-of-the-art smoke reconstruction
methods, from left to right: 4D-GS, STGS, PICT, LagrangianSplats, Ours and the
reference.}
\label{fig:comparison}
\end{figure}

We compare VFOM-GS with 4D-GS~\citep{wu20244dgs},
STGS~\citep{li2024spacetime}, PICT~\citep{chu2024pict} and
LagrangianSplats~\citep{tao2026lagrangian}. ScalarPurple benchmarks these methods
on images generated by path tracing real-capture density estimates under a single directional light, while Explosion tests their ability to recover high-frequency Niagara
smoke.  {Both ScalarPurple and Explosion use the \emph{reconstruction setting},
with the same shadowed training inputs and evaluation targets for VFOM-GS and
the baselines.
Because fitting shadowed images can bake shadows into Gaussian colours, we
first remove dark-coloured Gaussians, then freeze the colours of the remaining
Gaussians and optimise their extinction coefficients.}
Figure~\ref{fig:comparison} presents the qualitative comparison;
Table~\ref{tab:comparison} reports image-quality metrics for ScalarPurple and
Explosion. VFOM-GS achieves the best reported novel-view PSNR, SSIM and LPIPS
on both, exceeding the next-best reported PSNR by 0.95 and 1.01~dB, respectively.

\paragraph{Appearance-based Gaussian methods.}
Our method achieves state-of-the-art reconstruction quality  {on these
dense-view synthetic benchmarks} under a fixed directional light. In conventional 4DGS methods, each Gaussian may traverse multiple shadowed and unshadowed regions along its trajectory, requiring it
to capture rapid color variations and repeated abrupt changes
at shadow boundaries. Explicit
VFOM attenuation reduces the burden on color fitting, providing a
plausible explanation for the observed reconstruction improvement.

\paragraph{Physics-informed methods.}
PICT and LagrangianSplats impose trajectory or fluid-transport constraints that
help regularize incomplete observations; with dense image supervision, mismatch
between these priors and the rendered dynamics may instead limit image fitting,
but our results do not isolate this cause. LagrangianSplats achieves higher scores than STGS on both reported novel-view tests, but produces noticeably blurrier reconstructions.

\begin{table}[!htbp]
\centering
\footnotesize
\setlength{\tabcolsep}{3pt}
\caption{Reconstruction quality on ScalarPurple and Explosion under training
illumination. ``--'' denotes failed training.}
\label{tab:comparison}
\resizebox{\linewidth}{!}{%
\begin{tabular}{l ccc ccc ccc ccc}
\toprule
& \multicolumn{6}{c}{ScalarPurple} & \multicolumn{6}{c}{Explosion} \\
\cmidrule(lr){2-7} \cmidrule(lr){8-13}
& \multicolumn{3}{c}{Novel View} & \multicolumn{3}{c}{Training View}
& \multicolumn{3}{c}{Novel View} & \multicolumn{3}{c}{Training View} \\
\cmidrule(lr){2-4} \cmidrule(lr){5-7} \cmidrule(lr){8-10} \cmidrule(lr){11-13}
Models & PSNR$\uparrow$ & SSIM$\uparrow$ & LPIPS$\downarrow$
& PSNR$\uparrow$ & SSIM$\uparrow$ & LPIPS$\downarrow$
& PSNR$\uparrow$ & SSIM$\uparrow$ & LPIPS$\downarrow$
& PSNR$\uparrow$ & SSIM$\uparrow$ & LPIPS$\downarrow$ \\
\midrule
4D-GS~\citep{wu20244dgs} & 35.05 & 0.9305 & 0.0620 & 40.80 & 0.9624 & 0.0047 & 15.48 & 0.1068 & 0.4067 & 29.22 & 0.9321 & 0.0945 \\
STGS~\citep{li2024spacetime} & 26.53 & 0.9009 & 0.1257 & 39.64 & 0.9571 & 0.0528 & 28.95 & 0.9260 & 0.1054 & 27.61 & 0.9184 & 0.1172 \\
PICT~\citep{chu2024pict} & 33.96 & 0.9302 & 0.0578 & 34.31 & 0.9331 & 0.0554 & -- & -- & -- & -- & -- & -- \\
LagrangianSplats~\citep{tao2026lagrangian} & 38.34 & 0.9474 & 0.0541 & 41.01 & 0.9755 & 0.0365 & 29.31 & 0.9311 & 0.0962 & 31.70 & 0.9456 & 0.0816 \\
VFOM-GS (ours) & \textbf{39.29} & \textbf{0.9532} & \textbf{0.0313} & \textbf{43.29} & \textbf{0.9882} & \textbf{0.0033} & \textbf{30.32} & \textbf{0.9477} & \textbf{0.0408} & \textbf{35.10} & \textbf{0.9893} & \textbf{0.0033} \\
\bottomrule
\end{tabular}}
\end{table}

\FloatBarrier

\subsection{High-Frequency Detail and Lighting Consistency under Relighting}
\label{sec:relighting}

\begin{figure}[!htbp]
\centering
\includegraphics[width=\linewidth]{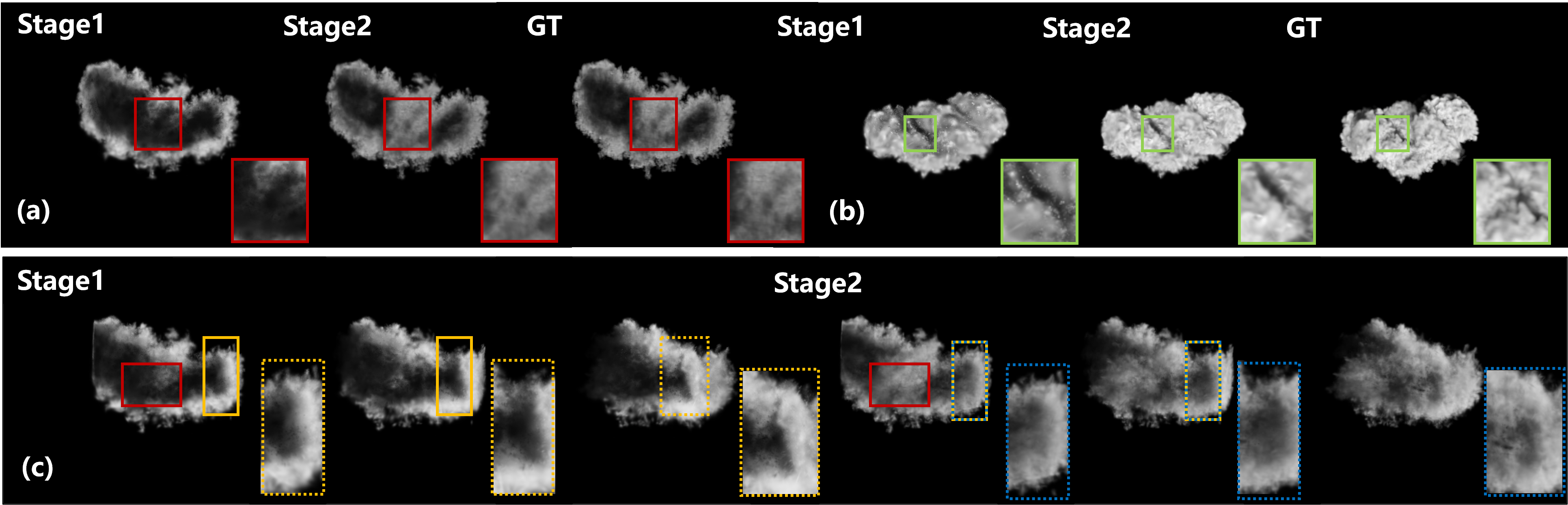}
\caption{Relighting results after shadow-free training(Stage 1) and shadow-aware refinement(Stage 2):
(a) back-lit shading at frame 150, (b) light-facing regions at frame 120 and
(c) shadow transitions under rotating directional illumination.}
\label{fig:relight}
\end{figure}

 {This Explosion experiment uses the optional \emph{gaming setting}
to evaluate relighting of reusable real-time assets.
We first perform \emph{shadow-free training} (Stage~1), fitting the Gaussian
representation to shadow-free images rendered from the source asset.
We then perform \emph{shadow-aware refinement} (Stage~2), freezing the Gaussian
colours and enabling VFOM while optimising
all remaining parameters, including extinction coefficients, against shadowed
images (Appendix~\ref{app:settings}).
We compare Stage~1 alone with Stage~1 followed by Stage~2 using the same VFOM
shadow renderer under novel viewpoints and lighting directions, isolating the
benefit of refinement rather than imposing shadow-free supervision on the
reconstruction setting in Section~\ref{sec:quality}.}
Figure~\ref{fig:relight} shows the relit reconstructions, and
Table~\ref{tab:relighting_quality} reports quantitative results
for panels (a, b).

\begin{table}[!htbp]
\centering
\begin{minipage}[t]{0.52\linewidth}
\vspace{0pt}
\caption{ {Relighting quality for Figure~\ref{fig:relight}(a, b), using the same test-time shadow renderer for both stages.}}
\label{tab:relighting_quality}
\footnotesize
\setlength{\tabcolsep}{2pt}
\renewcommand{\arraystretch}{1.15}
\begin{tabular*}{\linewidth}{@{\extracolsep{\fill}}lcccc@{}}
\toprule
Panel & Stage & PSNR$\uparrow$ & SSIM$\uparrow$ & LPIPS$\downarrow$ \\
\midrule
(a) Back-lit & 1 & 24.60 & 0.9493 & 0.0135 \\
             & 2 & \textbf{27.74} & 0.9498 & 0.0535 \\
(b) Light-facing & 1 & 25.71 & 0.9820 & 0.0051 \\
                 & 2 & \textbf{28.20} & 0.9716 & 0.0073 \\
\bottomrule
\end{tabular*}
\end{minipage}\hfill
\begin{minipage}[t]{0.45\linewidth}
\vspace{0pt}
\caption{ {Reconstruction ablation on Explosion ($K=3$; Section~\ref{sec:ablation_explosion}).}}
\label{tab:supp_explosion}
\footnotesize
\setlength{\tabcolsep}{2pt}
\renewcommand{\arraystretch}{1.15}
 {\begin{tabular*}{\linewidth}{@{\extracolsep{\fill}}lccc@{}}
\toprule
Configuration & PSNR$\uparrow$ & SSIM$\uparrow$ & LPIPS$\downarrow$ \\
\midrule
w/o VFOM, PDN & 23.09 &	0.946	& 0.0674 \\
w/o PDN &  23.27 &	0.940 &	0.0716 \\
with FOM, PDN & 22.73 &	0.951&	0.0772 \\
Full Model & \textbf{27.41}	& \textbf{0.965} &	\textbf{0.0595} \\
\bottomrule
\end{tabular*}}
\end{minipage}
\end{table}

\paragraph{Shadow quality.}
When relit, the reconstruction obtained through \emph{shadow-free training}
alone exhibits shading that deviates from the reference in backlit
regions and spurious darkening in light-facing regions as the smoke
diffuses (Figure~\ref{fig:relight}(a, b)). \emph{Shadow-aware refinement}
improves agreement with the reference shadow distribution while preserving
fine-scale details. PSNR improves in both reported cases, although SSIM and
LPIPS do not improve uniformly.
These artifacts indicate errors in the recovered model's light-side
attenuation rather than shadows baked into the \emph{shadow-free training} images.

\paragraph{Shadow transitions under rotating illumination.}
Figure~\ref{fig:relight}(c) compares the two training schemes under
novel lighting directions. \emph{Shadow-free training} alone produces
sharp shadow boundaries characteristic of opaque surfaces, whereas
\emph{shadow-aware refinement} better recovers the gradual self-shadowing
transitions of participating media.

\subsection{ {Reconstruction from Real ScalarFlow Captures}}
\label{sec:real_captures}

 {This sparse-view test uses original ScalarFlow captures from only five
cameras at $270\times480$ resolution, matching GauSmoke's training
setting~\citep{zhang2026gausmoke}. Since its implementation is unavailable, we
compare against its published results. We align each image's light direction
with its camera's viewing direction to approximate the camera-side softbox
lighting~\citep{eckert2019scalarflow}. Complementing the comparisons on
dense-view synthetic benchmarks (Table~\ref{tab:comparison}), VFOM-GS also
achieves competitive reconstruction quality on sparse-view real ScalarFlow captures on training views:
our PSNR (34.24~dB) is slightly lower than that of GauSmoke (34.83~dB) and
LagrangianSplats (35.97~dB), but
SSIM is higher and LPIPS lower than both (Table~\ref{tab:supp_scalarflow}).
Velocity priors may help LagrangianSplats under sparse observations.
Ours retains fine turbulence detail
(Figure~\ref{fig:supp_reconstruction_ablation}(a)) with 24.4~MB of storage,
versus 86~MB for LagrangianSplats.}  {For this ScalarFlow asset, our inference renderer achieves
645~FPS on the RTX~5060~Ti, the highest reported frame rate
among the compared methods.}

{\centering
\IfFileExists{figures/Ablation_PDN_VFOM.png}{%
\includegraphics[width=\linewidth]{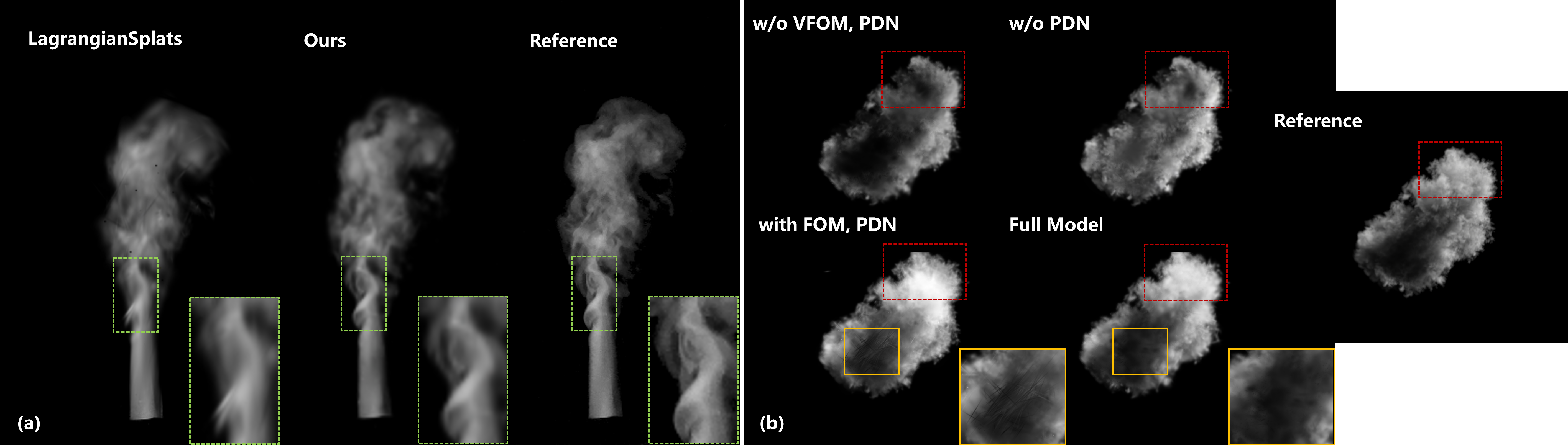}%
}{%
\fbox{\begin{minipage}{0.96\linewidth}
\centering {\texttt{\detokenize{Ablation_PDN_VFOM.png}}}\\[5pt]
 {(a) Original ScalarFlow capture reconstruction}\\[3pt]
 {(b) Explosion: w/o VFOM, PDN $\mid$ w/o PDN $\mid$ with FOM, PDN $\mid$ Full Model}
\end{minipage}}%
}
\captionof{figure}{ {Reconstruction comparisons on ScalarFlow (a) and ablations on Explosion (b).}}
\label{fig:supp_reconstruction_ablation}
\par}

{\centering
\captionof{table}{ {Reconstruction quality, storage, training time, and FPS on real ScalarFlow. Rendering FPS is measured on an RTX~5060~Ti for VFOM-GS and LagrangianSplats.}}
\label{tab:supp_scalarflow}
\label{tab:supp_training_cost}
\small
\setlength{\tabcolsep}{3pt}
\renewcommand{\arraystretch}{1.15}
 {\begin{tabular*}{\linewidth}{@{\extracolsep{\fill}}lccccccc@{}}
\toprule
& \multicolumn{3}{c}{Reconstruction quality} & \multicolumn{4}{c}{Storage, Training and Rendering} \\
\cmidrule(lr){2-4}\cmidrule(lr){5-8}
Method & PSNR$\uparrow$ & SSIM$\uparrow$ & LPIPS$\downarrow$ & \shortstack{Storage(MB)} & \shortstack{Train Time(h)} & \shortstack{Train\\GPU} & FPS$\uparrow$ \\
\midrule
\shortstack[l]{GauSmoke} & 34.83 & 0.955 & 0.0168 & 42 & \textbf{0.8} & \shortstack{RTX3090} & 114 \\
\shortstack[l]{LagrangianSplats} & \textbf{35.97} & 0.9554 & 0.0954 & 86 & 5.6 & \shortstack{TeslaV100} & 33 \\
VFOM-GS (ours) & 34.24 & \textbf{0.9838} & \textbf{0.0040} & \textbf{24.4} & 5.1 & \shortstack{TeslaV100} & \textbf{645} \\
\bottomrule
\end{tabular*}}
\par}

\FloatBarrier

\subsection{Ablation: Per-Pixel Depth Normalization}
\label{sec:ablation_pdn}

\begin{figure}[!htbp]
\centering
\includegraphics[width=\linewidth]{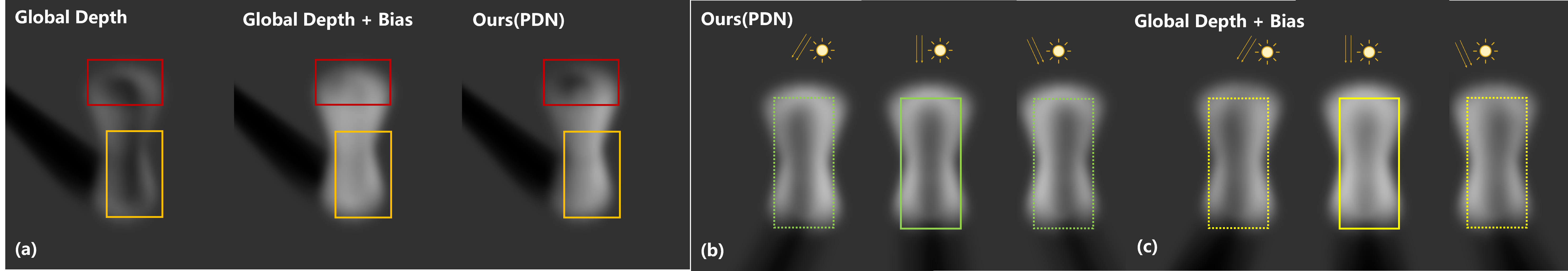}
\caption{PDN ablation on the procedural sandglass model}
\label{fig:ablation}
\end{figure}

{Using a procedural sandglass model, we compare PDN with a shared depth
interval, with and without reduced shadow strength, keeping Fourier order
and all other rendering settings fixed.}
{Reducing shadow strength changes brightness but leaves misplaced darkening
on light-facing regions (Figure~\ref{fig:ablation}(a)). PDN adapts the Fourier
interval to each light ray's occupied depth range, improving shadow consistency
under rotating illumination (b--c), while the manually tuned strength remains
fixed. Here, stability means reducing numerical artifacts while preserving
genuine self-shadow changes, not maintaining constant shadow intensity.}

\subsection{ {Reconstruction Ablation on Explosion}}
\label{sec:ablation_explosion}

 {Figure~\ref{fig:supp_reconstruction_ablation}(b) illustrates four outcomes on
the complete smoke reconstruction task, with $K=3$ for the FOM and VFOM variants.
\textbf{Without shadow modeling}, training bakes shadows into Gaussian RGB,
so previously shadowed regions remain dark even when they become light-facing
under relighting (red dashed boxes). \textbf{Without PDN}, inaccurate shadow
estimates hinder the recovery of extinction coefficients. \textbf{With FOM},
each Gaussian is treated as an infinitesimally thin event,
increasing sharp, spike-like noise during reconstruction (yellow solid boxes).
\textbf{With VFOM}, analytic integration of finite-width Gaussian profiles
preserves their volumetric extent in the light-side encoding, reducing these
artifacts and reconstructing smoke with a fuller sense of thickness (Table~\ref{tab:supp_explosion}).}

\subsection{ {Relighting and Environmental Interaction}}
\label{sec:interaction}
\label{sec:colored_lighting}

\begin{figure}[!htbp]
\centering
\includegraphics[width=0.85\linewidth]{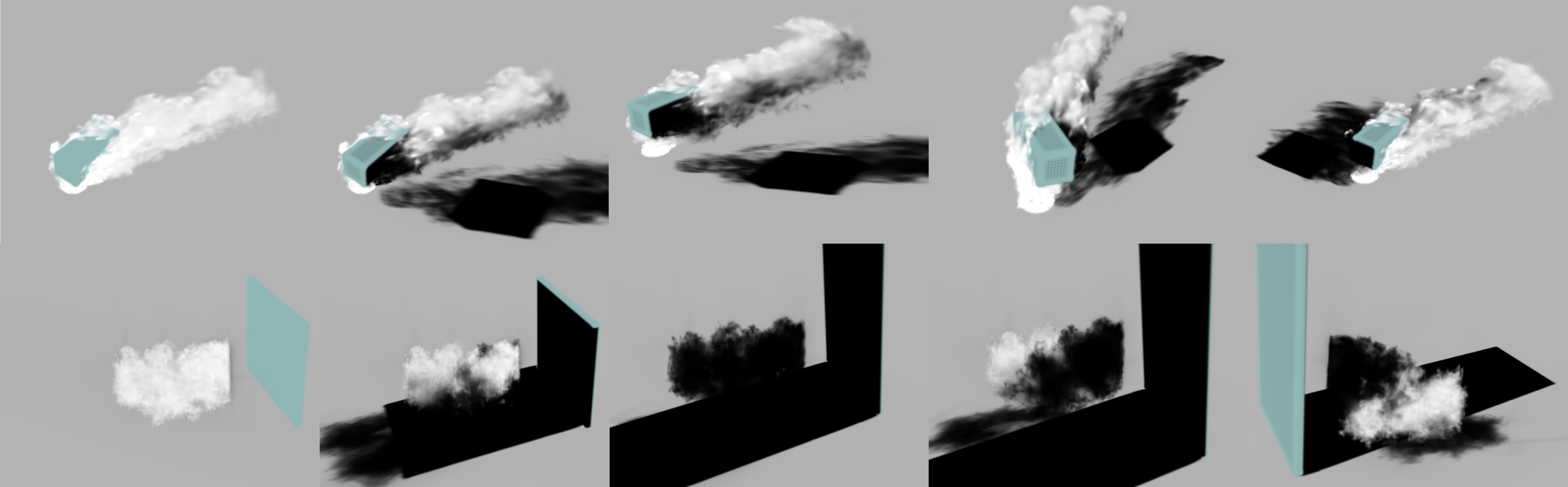}
\caption{ {Reconstructed smoke casts shadows and receives shadows cast by opaque occluders.}}
\label{fig:environment}
\end{figure}

\begin{figure}[!htbp]
\centering
\includegraphics[width=0.85\linewidth]{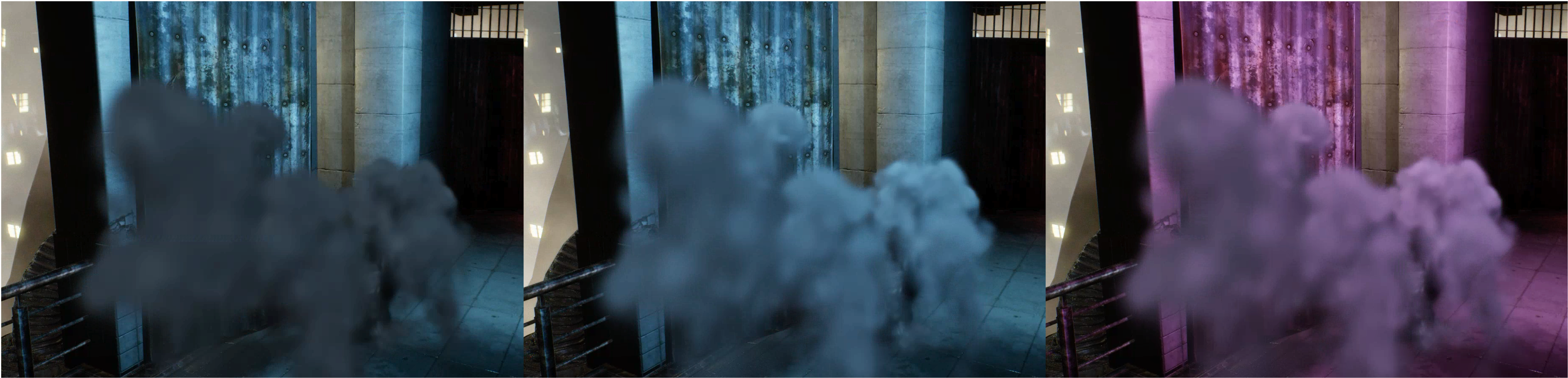}
\caption{ {Left to right: w/o local-light shading or GI; with local blue/purple-light shading and GI.}}
\label{fig:interaction_gi}
\end{figure}

 {Figure~\ref{fig:environment} demonstrates two forms of environmental interaction:
the reconstructed smoke casts soft shadows onto the floor as the lighting
direction changes and receives shadows cast by opaque occluders.} Both use
the light-side transmittance of the same rendering pipeline, without additional
supervision for these interactions.
 {Figure~\ref{fig:interaction_gi} shows our Gaussian smoke relighting in UE~5.8,
where we additionally apply light shading by heuristically sampling and
accumulating direct-light contributions. Direct-light shading uses VFOM
transmittance, while indirect illumination is obtained by sampling
Lumen\footnote{\href{https://dev.epicgames.com/documentation/unreal-engine/lumen-global-illumination-and-reflections-in-unreal-engine}{\underline{Lumen}} is Unreal Engine's dynamic global illumination system.} irradiance.
This experiment yields visually plausibleresults with local colored lights
and GI, demonstrating the potential for richer lighting applications.
Similarly, environment lighting could be approximated by sampling an
environment map and accumulating weighted point-light contributions.
Meanwhile, we could compute VFOM shadow maps separately for multiple
directional lights and sum their shadowed contributions.
Appendix~\ref{app:colored_lighting} provides further details and additional
results without refitting (Figure~\ref{fig:supp_colored}).}

\subsection{Preliminary Engine Application}
\label{sec:performance}

Our UE5.8 plugin implements VFOM-GS smoke rendering
and shadow relighting. Table~\ref{tab:performance} shows lower storage and render time than Niagara(ray marching of prebaked voxel sequences).

\begin{table}[!htbp]
\centering
\caption{Storage, render time and representation details of Niagara and VFOM-GS
in UE~5.8.}
\label{tab:performance}
\small
\begin{tabular}{ll ccl}
\toprule
Dataset & Method & Storage (MB) & Render (ms) & Representation \\
\midrule
GasWall & Niagara & 70.52 & 2.5 & $300\times300\times500$ voxels \\
        & VFOM-GS (ours) & 12.98 & 1.07 & 76,000 Gaussians \\
\midrule
Explosion & Niagara & 85.84 & 3.0 & $300\times300\times500$ voxels \\
          & VFOM-GS (ours) & 13.36 & 1.35 & 80,000 Gaussians \\
\bottomrule
\end{tabular}
\end{table}
\FloatBarrier

\section{Discussion}
\label{sec:discussion}

 {VFOM models direct-light attenuation.
Under dynamic lighting, it renders shadows that remain consistent with changes in illumination.
Section~\ref{sec:interaction} demonstrates additional light shading through
heuristic sampling and accumulation of direct and indirect illumination,
using Lumen irradiance for GI.}
Finite-order and boundary errors can leave residual ringing, and differentiating
the light pass adds training cost that grows with Gaussian footprint and
light-map resolution.
 {It's noticed that GasWall exhibits temporal shadow flickering under relighting, possibly due to insufficiently constrained interior density.}

\section{Conclusions}
\label{sec:conclusion}

We presented VFOM-GS, a shadow-aware framework for reconstructing dynamic smoke
from synthetic multi-view images. Analytic Gaussian Fourier encoding and PDN
couple light-side attenuation to the reconstructed density, reducing the burden
of explaining self-shadow variation through color alone. VFOM-GS achieves the
best reported novel-view metrics among the evaluated state-of-the-art baselines
on ScalarPurple and Explosion, while preserving high-frequency detail and enabling
relighting and environmental shadow interaction. A preliminary engine example
also demonstrates its potential for  {real-time rendering and} digital content creation.

\clearpage

\bibliographystyle{iclr2027_conference}
\bibliography{iclr2027_conference}

\appendix
\section{Core Notation}
\label{app:notation}

Table~\ref{tab:notation} lists quantities shared across the formulation;
local derivation and implementation symbols are defined where used.
Indices $i,j,k$ enumerate Gaussians, $\vx$ is a world-space position, and $\vp$
is a light or camera pixel. Lengths use a consistent world unit; optical depth
and Fourier coefficients are dimensionless. Time dependence is suppressed,
and hats denote finite-order estimates.

\begingroup
\small
\renewcommand{\arraystretch}{1.12}
\begin{longtable}{p{0.25\linewidth}p{0.67\linewidth}}
\caption{Core symbols and physical conventions.}\label{tab:notation}\\
\toprule
Symbol & Definition \\
\midrule
\endfirsthead
\multicolumn{2}{l}{Table~\ref{tab:notation} (continued)}\\
\toprule
Symbol & Definition \\
\midrule
\endhead
\bottomrule
\endfoot
\multicolumn{2}{l}{\textbf{Gaussians and rays}}\\
$\vmu_k$, $\Sigma_k$ & Gaussian centre and covariance, in length and length-squared units. \\
$\mathcal G_{3D}$ & Dimensionless unit-peak 3D Gaussian kernel. \\
$\vr_{\vp}(z)$ & Ray $\mathbf o_{\vp}+z\mathbf v$ with origin $\mathbf o_{\vp}$, unit direction $\mathbf v$, and physical depth $z$. \\
$z_k$, $\ell_k$ & Peak depth and standard deviation of a Gaussian restricted to a ray, both in length units. \\
$G_{p,k}$ & Dimensionless peak value of the ray-restricted Gaussian. \\
\midrule
\multicolumn{2}{l}{\textbf{Extinction and transmittance}}\\
$o_k$ & Learned parameter in $[0,1]$ used to parameterize extinction. \\
$\kappa_k$ & Gaussian extinction amplitude in inverse-length units (Equation~\ref{eq:reparam}). \\
$\sigma(\vx)$ & Extinction field $\sum_k\kappa_k\mathcal G_{3D}(\vx;\vmu_k,\Sigma_k)$, in inverse-length units. \\
$\tau_k$ & Full-line optical thickness $\sqrt{2\pi}\kappa_k\ell_kG_{p,k}$ on a specified ray. \\
$\omega_k^{\rm vol}$ & VFOM deposit weight $2\tau_k$. \\
$\tau(d)$, $\hat\tau(d)$ & Cumulative optical depth from $z_{\min}$ to $D^{-1}(d)$ and its estimate. \\
$T(d)$, $\hat T(d)$ & Physical transmittance $e^{-\tau(d)}$ and its estimate $e^{-\max(\hat\tau(d),0)}$. \\
\midrule
\multicolumn{2}{l}{\textbf{Depth coordinates and Fourier encoding}}\\
$z_{\min},z_{\max},z_r$ & Per-light-pixel interval bounds and range $z_r=z_{\max}-z_{\min}>0$, all in world-length units. \\
$D$, $d$, $x$ & Affine depth map $D(z)=(z-z_{\min})/z_r$ and dimensionless normalized depth; $x$ is the same scalar coordinate in Fourier derivations, not the vector $\vx$. \\
$d_k=x_k$, $\phi_k$ & Normalized ray-profile peak $D(z_k)$ and phase $2\pi d_k$ (radians). \\
$z_i$, $d_i$ & Receiver depth sampled at Gaussian $i$'s centre for light-side shading, and its normalized query coordinate. This receiver is distinct from an occluder's ray-dependent peak $z_k$. \\
$\nu$, $\eta$ & Coordinate Jacobian $D'(z)=1/z_r$ (inverse length) and its inverse $\eta=z_r$ (length); $\eta$ is not an extra transmittance multiplier. \\
$s_k$ & Dimensionless normalized ray width $\nu\ell_k$; not a 3D principal scale $s_{a,k}$. \\
$\sigma_{\vp}(x)$ & Optical-depth density per unit normalized depth, $\sigma(\vr_{\vp}(D^{-1}(x)))/\nu=\sum_k\tau_k\mathcal N(x;x_k,s_k)$; dimensionless. \\
$\widetilde\sigma_{\vp}$, $\hat\sigma_{\vp}$ & Period-one extension $\sum_{q\in\mathbb Z}\sigma_{\vp}(x+q)$ and its truncated Fourier reconstruction, respectively. $q$ indexes periodic copies. \\
$\mathcal N(x;x_k,s_k)$ & Unit-integral 1D Gaussian with mean $x_k$ and standard deviation $s_k$, not variance $s_k$. \\
$a'_0,a'_m,b'_m$ & Legacy FOM DC, cosine and sine coefficients; $a'_0/2$ is the integrated optical mass. \\
$F_0,F_m^{\cos},F_m^{\sin}$ & VFOM DC, cosine and sine coefficients; $F_0/2=\sum_k\tau_k$. All retain optical-mass units (dimensionless). \\
$\Lambda_{m,k}$ & Gaussian spectral envelope $\exp(-2\pi^2m^2s_k^2)$ included in every VFOM harmonic; it encodes finite thickness, not an additional learned opacity. \\
$\mathcal F$, $\mathrm i$ & Fourier transform with kernel $e^{-2\pi\mathrm i m x}$ and imaginary unit; $\mathrm i$ in the transform is unrelated to the Gaussian index $i$. \\
$z_n,z_f$, $z_{\rm ndc}$ & Orthographic near/far depths (length) and dimensionless NDC depth $2(z-z_n)/(z_f-z_n)-1$. \\
$\ell_{k,\rm ndc}$ & Dimensionless width $2\ell_k/(z_f-z_n)$ in NDC; conversion to the frustum's $[0,1]$ coordinate gives $\ell_k/(z_f-z_n)$, distinct from PDN width $s_k$. \\
$b$ & Nonnegative receiver bias in normalized depth; physical displacement is $bz_r$. The query is clamped to $[0,1]$. \\
\midrule
\multicolumn{2}{l}{\textbf{Training, diagnostics and auxiliary notation}}\\
$L$, $\mathcal L_{\mathrm{img}}$ & Total objective and image loss; $L=\mathcal L_{\mathrm{img}}+\lambda_{\mathrm{aniso}}\mathcal L_{\mathrm{aniso}}$. \\
$I_{\mathrm{pred}},I_{\mathrm{ref}}$ & Predicted and target images; targets are shadow-free for shadow-free training and shadowed for shadow-aware refinement. \\
$\mathcal L_1$, $\mathcal L_{\mathrm{DSSIM}}$ & Mean absolute image error and $1-\operatorname{SSIM}(I_{\mathrm{pred}},I_{\mathrm{ref}})$, following the SpacetimeGS loss convention. \\
$\lambda_{\mathrm{ssim}}$ & Mixing weight for the structural term; the reference implementation defaults to $0.2$. \\
$\mathcal L_{\mathrm{aniso}}$, $\lambda_{\mathrm{aniso}}$ & FluidGS anisotropic scale penalty and its nonnegative weight, respectively (Equation~\ref{eq:aniso}). \\
$\tau_{\rm cut}$ & Dimensionless early-termination threshold on accumulated optical thickness; the matching transmittance threshold is $e^{-\tau_{\rm cut}}$. \\
$\mu,\sigma_d,\alpha$ & Figure~\ref{fig:gibbs} only: normalized depth position, Gaussian width along the normalized ray-depth axis, and the illustrated extinction coefficient. This $\alpha$ is not compositing opacity $\alpha_i$. \\
$\delta$ & Dirac distribution used to describe legacy infinitely thin extinction events. \\
$\top$, $\partial$, $\nabla$ & Matrix transpose, partial derivative, and gradient, respectively; $\exp$ and $\log$ use the natural base. \\
\end{longtable}
\endgroup

\section{FOM Weight Convention and Reconstruction}
\label{app:fom}

This appendix summarizes the optical-thickness weights and coefficient
normalization used by legacy FOM and VFOM.

\subsection{Optical-Thickness Weights}
\label{app:omega_derivation}

Both methods use $\omega=2\tau$, but obtain the optical thickness from
different representations.

\paragraph{Screen-space optical thickness.}
For the legacy baseline, Beer--Lambert inversion of
$T_i=1-\alpha_i=\exp(-\tau_i^{\text{screen}})$ gives
\begin{equation}
\tau_i^{\text{screen}} \;=\; -\ln(1-\alpha_i).
\label{eq:tau_screen}
\end{equation}
This surrogate does not depend on the Gaussian's extent along the light ray.
VFOM instead uses the analytic line integral in
Equation~\ref{eq:vol3dgs_tau}.

\paragraph{Shared Fourier convention.}
We use the real Fourier convention with a halved DC term, so
$F_0/2=\sum_k\tau_k$ and each Gaussian deposits $\omega_k=2\tau_k$.
The two optical-thickness parameterizations are:
\begin{center}
\begin{tabular}{lll}
\toprule
Method & Per-occluder $\tau$ & Resulting $\omega = 2\tau$ \\
\midrule
Legacy FOM &
$\tau_i^{\text{screen}} = -\ln(1-\alpha_i)$ &
$\omega_i^{\text{legacy}} = -2\ln(1-\alpha_i)$ \\
VFOM (ours) &
$\tau_k = \sqrt{2\pi}\,\kappa_k\,\ell_k\,G_{p,k}$ &
$\omega_k^{\text{vol}} = 2\sqrt{2\pi}\,\kappa_k\,\ell_k\,G_{p,k}$ \\
\bottomrule
\end{tabular}
\end{center}
The weight convention is shared; the density profile represented by the
Fourier coefficients is derived in Appendix~\ref{app:density_derivation}.

\section{Density-Field Fourier Encoding}
\label{app:encoding}

\subsection{Ray-Restricted Gaussian Geometry}
\label{app:ray_geometry}

For the unit-peak Gaussian of Equation~\ref{eq:vol_density}, let
$Q_k=\Sigma_k^{-1}$, $\mathbf h_k=\mathbf o_{\vp}-\vmu_k$, and
$\vr_{\vp}(z)=\mathbf o_{\vp}+z\mathbf v$ with $\|\mathbf v\|=1$.
Completing the square gives
\begin{equation}
\begin{aligned}
A_k&=\mathbf v^\top Q_k\mathbf v,\qquad
z_k=-\frac{\mathbf v^\top Q_k\mathbf h_k}{A_k},\qquad
\ell_k=A_k^{-1/2},\\
G_{p,k}&=\exp\!\left[-\frac12\left(\mathbf h_k^\top Q_k\mathbf h_k-
\frac{(\mathbf v^\top Q_k\mathbf h_k)^2}{A_k}\right)\right].
\end{aligned}
\label{eq:ray_profile_parameters}
\end{equation}
so $\mathcal G_{3D}(\vr_{\vp}(z))=G_{p,k}
\exp[-(z-z_k)^2/(2\ell_k^2)]$. Integrating this profile proves
Equation~\ref{eq:vol3dgs_tau}. Here $z_k$ is the peak along a particular ray;
for a general anisotropic Gaussian it need not equal the projected 3D-center
depth. Likewise, $\ell_k$ is a ray restriction, not the marginal projected
width $\sqrt{\mathbf v^\top\Sigma_k\mathbf v}$.

All covariance entries use squared world-length units. If an implementation
stores a differently scaled shape matrix or normalized depth width, it must
convert it to this convention before evaluating optical mass. The receiver
depth $z_i$ used for shadow lookup at a Gaussian center remains a sampling
location, distinct from the peak $z_k$ of each occluder's ray profile.

\subsection{Gaussian Fourier Coefficients}
\label{app:density_derivation}

Let $x=D(z)$ with $\nu=D'(z)>0$. Conservation of optical depth under this
coordinate change defines the phase-coordinate density:
\begin{equation}
\sigma_{\vp}(x)=\frac{\sigma(\vr_{\vp}(D^{-1}(x)))}{\nu}
=\sum_k\tau_k\mathcal N(x;x_k,s_k),\qquad
x_k=D(z_k),\quad s_k=\nu\ell_k.
\label{eq:ray_density}
\end{equation}
Here $\mathcal N(x;x_k,s_k)$ is a unit-integral Gaussian with standard
deviation $s_k$, and each component integrates to $\tau_k$ on the real line.
The period-one extension $\widetilde\sigma_{\vp}(x)=
\sum_{q\in\mathbb Z}\sigma_{\vp}(x+q)$ has Fourier coefficients obtained
from the real-line Gaussian transform. It approximates the physical profile
inside $[0,1]$ when tails outside the fitted interval are negligible; otherwise
periodic images introduce boundary error. Finite Gaussian extent and interval
padding therefore matter independently of the truncation order.

\paragraph{Gaussian Fourier coefficients.}
For $m\geq1$, the real coefficients of this periodic representation are
\begin{equation}
F^{\cos}_m \;=\; 2\!\int_{-\infty}^{\infty}\!\!\sigma_{\vp}(x)\cos(2\pi m x)\,dx,
\qquad
F^{\sin}_m \;=\; 2\!\int_{-\infty}^{\infty}\!\!\sigma_{\vp}(x)\sin(2\pi m x)\,dx,
\label{eq:fourier_inner}
\end{equation}
which, packing the real cosine/sine pair into a single complex integral, is
just the standard Fourier transform of $\sigma_{\vp}$ evaluated at frequency
$m$. We denote the Fourier transform by $\mathcal F$ to distinguish it from
the reconstructed density $\hat\sigma_{\vp}$:
\begin{equation}
\mathcal F[\sigma_{\vp}](m)
\;\triangleq\; \int_{-\infty}^{\infty}\!\!\sigma_{\vp}(x)\,e^{-2\pi i m x}\,dx
\;=\; \tfrac{1}{2}\bigl(F^{\cos}_m - i\,F^{\sin}_m\bigr).
\label{eq:fourier_complex}
\end{equation}
Because $\sigma_{\vp}$ is a \emph{linear} combination of Gaussians
(Equation~\ref{eq:ray_density}), the Fourier transform passes through the sum,
\begin{equation}
\mathcal F[\sigma_{\vp}](m) \;=\; \sum_k \tau_k\;
\mathcal F[\mathcal{N}(\,\cdot\,;\,x_k,\,s_k)](m),
\label{eq:fourier_linear}
\end{equation}
and it is now sufficient to compute the Fourier transform of a single
Gaussian. Completing the square in the exponent gives the standard identity
\begin{equation}
\mathcal F[\mathcal{N}(\,\cdot\,;\,x_k,\,s_k)](m)
\;=\; \int_{-\infty}^{\infty}\!\!\frac{1}{\sqrt{2\pi}\,s_k}
\exp\!\Bigl(-\tfrac{(x-x_k)^2}{2 s_k^2}\Bigr)e^{-2\pi i m x}\,dx
\;=\; e^{-2\pi i m x_k}\;
\underbrace{\exp\!\Bigl(-2\pi^{2} m^{2} s_k^{2}\Bigr)}_{\displaystyle \Lambda_{m,k}},
\label{eq:gauss_ft}
\end{equation}
Substituting Equation~\ref{eq:gauss_ft} into
Equation~\ref{eq:fourier_linear} and separating real and imaginary parts
recovers the coefficients in Equation~\ref{eq:vfom_coeff_main}, with
$x_k=d_k$ and $\omega_k=2\tau_k$. The envelope is
$\Lambda_{m,k}=\exp(-2\pi^2m^2s_k^2)$, as given in
Equation~\ref{eq:lowpass_main}.

The DC term is $F_0=2\sum_k\tau_k$, since the Gaussian envelope equals one
at zero frequency. The phase records position $x_k$ and the envelope records
normalized extent $s_k$.

\subsection{Gaussian Envelope under Depth Normalization}
\label{app:lowpass}

Under PDN, $\nu=1/z_r$ and $s_k=\ell_k/z_r$, giving
\begin{equation}
\Lambda_{m,k}=\exp\!\left(-\frac{2\pi^2m^2\ell_k^2}{z_r^2}\right).
\label{eq:lowpass_pdn}
\end{equation}
The Gaussian spectrum decays with frequency but is not strictly band-limited.
Its envelope attenuates high-frequency contributions according to the
normalized width $\ell_k/z_r$; the approximation limits are summarized after
Equation~\ref{eq:vfom_reconstruct}.

\subsection{ {Fourier-Order Comparison Against Exact Integration}}
\label{sec:fourier_accuracy}

 {Figure~\ref{fig:supp_fourier_order} evaluates overlapping Gaussians with
different optical thicknesses. For each configuration, we keep the Gaussian
field fixed and compare FOM and VFOM transmittance curves and their errors
against exact integration at $K=3,7,11$. This tests the effect of both the
shadow representation and Fourier order in the presence of volumetric overlap.
At $K=7$, VFOM's discrepancy from the reference is already small in the tested
cases, supporting our default choice of $K=7$ unless otherwise stated.
The reconstruction ablation in Section~\ref{sec:ablation_explosion} uses $K=3$.
Separately, reconstruction PSNRs are close: 27.41 dB at $K=3$ in
Table~\ref{tab:supp_explosion} and 28.20 dB for the $K=7$ light-facing result
in Section~\ref{sec:relighting} (Table~\ref{tab:relighting_quality}),
a modest 0.79 dB gap.}

{\centering
\IfFileExists{figures/Ablation_K.png}{%
\includegraphics[width=\linewidth]{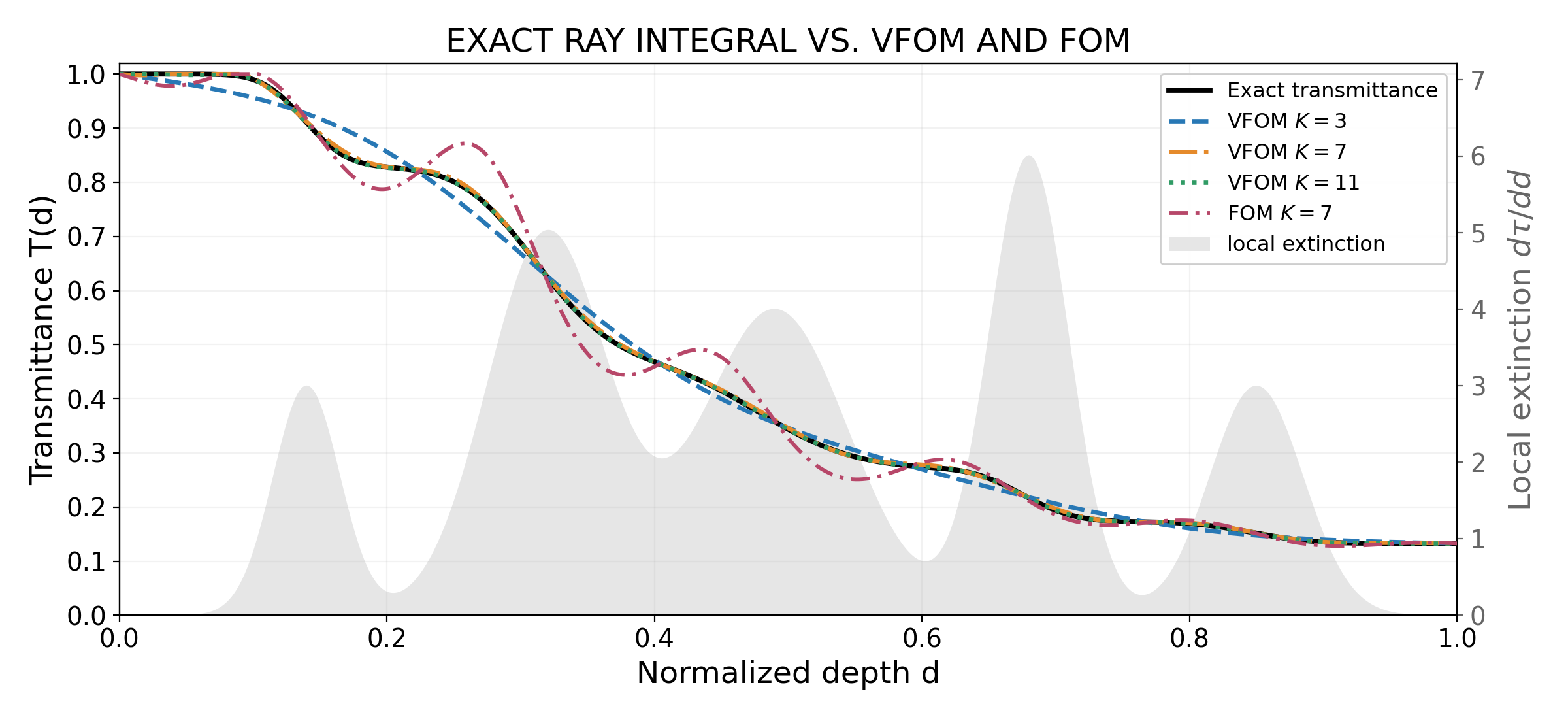}%
}{%
\IfFileExists{Ablation_K.png}{%
\includegraphics[width=\linewidth]{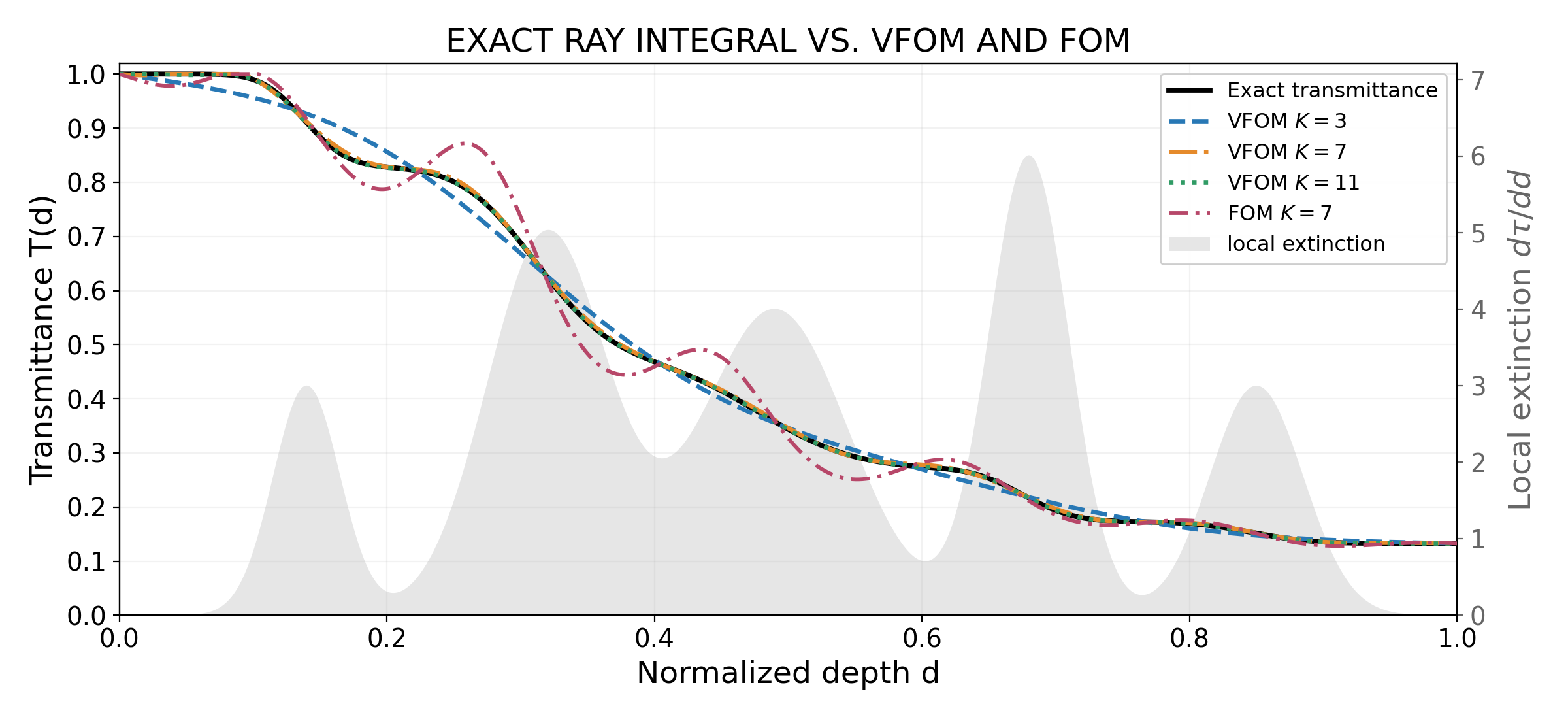}%
}{%
\fbox{\begin{minipage}{0.96\linewidth}
\centering {\texttt{\detokenize{Ablation_K.png}}}\\[5pt]
 {Image not found: add the supplied Fourier-order comparison figure.}
\end{minipage}}%
}}
\captionof{figure}{ {FOM and VFOM transmittance and their errors relative to
exact integration at $K=3,7,11$, evaluated on the same fields of overlapping
Gaussians with different optical thicknesses.}}
\label{fig:supp_fourier_order}
\par}

\section{Implementation and Differentiable Training}
\label{app:training}
\label{sec:training}

This appendix collects the two-pass rendering pipeline, density
parameterization, implementation scalars, gradients, and training settings.

\paragraph{Implementation basis.}
Our implementation builds on Spacetime Gaussian Feature Splatting
(STGS)~\citep{li2024spacetime} and incorporates Vol3DGS-based volumetric
rendering~\citep{vol3dgs2024}, consistent with GauSmoke~\citep{zhang2026gausmoke},
a state-of-the-art smoke reconstruction method presented at SIGGRAPH~2026;
since GauSmoke already reports ablations supporting volumetric rendering,
we focus on VFOM and PDN rather than repeating the corresponding volumetric
Gaussian baseline ablations.

\subsection{ {Temporal Scene Parameterization}}
\label{app:temporal}

{
We adopt the STGS temporal formulation~\citep{li2024spacetime} with a quadratic
translation trajectory and a normalized, linearly time-varying quaternion:
\begin{equation}
\begin{aligned}
\Delta t_i &= t-t_i,\\
\boldsymbol\mu_i(t) &= \boldsymbol\mu_i^0
 + \mathbf b_{i,1}\Delta t_i + \mathbf b_{i,2}\Delta t_i^2,\\
\mathbf q_i(t) &= \operatorname{normalize}
 \!\left(\mathbf q_i^0+\boldsymbol\omega_i^{\rm rot}\Delta t_i\right).
\end{aligned}
\label{eq:temporal_motion}
\end{equation}
Here $t_i$ is the temporal center, $\mathbf b_{i,1}$ and $\mathbf b_{i,2}$
are translation coefficients, and $\boldsymbol\omega_i^{\rm rot}$ is the
quaternion update coefficient.
The principal spatial scales are time-independent, while temporal activity
modulates the extinction amplitude:
\begin{equation}
\begin{aligned}
\mathbf s_i &= \exp\!\left(\boldsymbol\ell_i^{\rm scale}\right),\\
g_i(t) &= \exp\!\left[-\left(\frac{t-t_i}{\exp(\eta_i^{\rm time})}\right)^2\right],\\
\kappa_i(t) &= \kappa_{i,0}\,g_i(t).
\end{aligned}
\label{eq:temporal_activity}
\end{equation}
Here $\boldsymbol\ell_i^{\rm scale}$ and $\eta_i^{\rm time}$ are the learned
log spatial scales and log temporal width, respectively, and $\kappa_{i,0}$
is obtained from the opacity-to-density reparameterization in
Equation~\ref{eq:reparam} before multiplication by $g_i(t)$.
The camera and light passes use this same time-dependent density.
}

\subsection{Two-Pass Forward Pipeline}
\label{app:forward}

\paragraph{Light-camera setup.}
\label{app:light_setup}
 {We use a fixed orthographic frustum centered at the origin, with
light-space bounds $x_L,y_L\in[-10,10]$ and $z_L\in[-500,500]$, rather than
an automatically fitted, time-varying bounding box.
PDN adapts each light ray's local depth interval within this fixed frustum.}

\paragraph{Light pass.}
The \texttt{lightPreprocess} stage prepares each Gaussian's light-space
footprint and depth extent. The \texttt{constructFOSMCUDA} kernel then
traverses each light tile twice. Sub-pass~A accumulates
$\sum_k\omega_k^{\text{vol}}$ front-to-back and reduces
$(z_{\min},z_{\max})$, subject to the early-out settings in
Appendix~\ref{app:settings}. Sub-pass~B replays the retained Gaussians and
accumulates Equation~\ref{eq:vfom_coeff_main} with $\nu=1/z_r$.
Both traversals use the same omega formula and contributing set, so that
the forward and backward passes share the normalization interval.

The ray-profile quantities $G_{p,k}$, $z_k$ and $\ell_k$ follow
Appendix~\ref{app:ray_geometry}. The physical width enters $\omega_k^{\rm vol}$,
whereas $s_k=\ell_k/z_r$ enters $\Lambda_{m,k}$, evaluated for every harmonic.
For orthographic NDC depth $z_{\rm ndc}=2(z-z_n)/(z_f-z_n)-1$, the corresponding
width is $\ell_{k,\rm ndc}=2\ell_k/(z_f-z_n)$; converting it to a $[0,1]$
frustum coordinate halves this width once, not twice. Such coordinate widths
must not replace the physical $\ell_k$ in the optical mass.

\paragraph{Camera pass.}
The \texttt{renderWithFOSM} kernel projects each Gaussian center into light
space, queries the Fourier coefficients, and evaluates the shadow
transmittance. The color is multiplied by $\hat T I_{\mathrm{light}}$ before
alpha compositing. The implementation-level query is specified in
Appendix~\ref{app:phase_scale}.

\subsection{Density Reparameterization}
\label{app:impl}
The volumetric density amplitude $\kappa_k$ used throughout
Section~\ref{sec:vfosm} is the Vol3DGS reparameterization~\citep{vol3dgs2024}
of the learned opacity $o_k \in [0,1]$ and the three principal scales
$(s_{x,k}, s_{y,k}, s_{z,k})$ of the Gaussian,
\begin{equation}
\kappa_k \;=\; -\log\!\bigl(1-0.99\,o_k\bigr)\cdot
\frac{1}{3}\!\left(\frac{1}{s_{x,k}} + \frac{1}{s_{y,k}} + \frac{1}{s_{z,k}}\right).
\label{eq:reparam}
\end{equation}
The factor $-\log(1-0.99o_k)$ is dimensionless and bounded by $\log100$;
the mean inverse scale supplies the inverse-length unit. This couples extinction
to opacity and scale without implying exact density preservation under splitting.
The partial derivatives are
\begin{equation}
\frac{\partial \kappa_k}{\partial o_k}
\;=\; \frac{0.99}{1-0.99\,o_k}\cdot
\frac{1}{3}\!\left(\frac{1}{s_{x,k}}+\frac{1}{s_{y,k}}+\frac{1}{s_{z,k}}\right),
\qquad
\frac{\partial \kappa_k}{\partial s_{a,k}}
\;=\; \frac{\log(1-0.99\,o_k)}{3\,s_{a,k}^{2}}
\qquad(a\in\{x,y,z\}),
\label{eq:reparam_grad}
\end{equation}
These derivatives enter the backward pass in Appendix~\ref{app:gradients}.
 {Equations~\ref{eq:reparam}--\ref{eq:reparam_grad} give the base
amplitude $\kappa_{k,0}$ and its opacity/scale derivatives before temporal modulation;
at time $t$, these are multiplied by $g_k(t)$ from Equation~\ref{eq:temporal_activity}.}

\subsection{Depth Scale and Receiver Bias}
\label{app:phase_scale}

The phase density in Equation~\ref{eq:ray_density} already includes the
coordinate Jacobian. With $\eta=1/\nu=z_r$ denoting only the inverse
coordinate scale, conservation of optical depth gives
\begin{equation}
\tau(d)=\int_0^d\sigma_{\vp}(u)\,du
=\int_{z_{\min}}^{D^{-1}(d)}\sigma(\vr_{\vp}(z))\,dz.
\label{eq:phase_scale_result}
\end{equation}
Thus $\hat\tau$ is dimensionless optical depth, and the transmittance exponent
must not be multiplied by $\eta$ again. A nonnegative dimensionless bias $b$
shifts the receiver in normalized depth; its physical displacement is $b z_r$.
The query, including clamping to the represented interval, is
\begin{equation}
\hat T(d_i)=\exp[-\max(\hat\tau(d_i),0)],\qquad
 d_i=\min(1,\max(0,D(z_i)-b)),
\label{eq:impl_transmittance}
\end{equation}
with the same per-pixel bounds used during encoding and querying. At $d=1$,
Equation~\ref{eq:vfom_reconstruct} returns $F_0/2=\sum_k\tau_k$; at $d=0$,
it returns zero. Empty rays have $\hat T=1$. A nonzero interval is required
for nonempty rays, and converting a coordinate width never rescales an already
integrated optical mass.

\subsection{Differentiable Shadow Computation}
\label{app:gradients}

Differentiation through both rendering passes lets shadow supervision update
density and geometry, rather than only the appearance term. For the
volumetric weight in Equation~\ref{eq:omega_vol}, the partial derivatives are
\begin{equation}
\frac{\partial \omega_k^{\text{vol}}}{\partial \kappa_k}
\;=\; 2\sqrt{2\pi}\,\ell_{k}\,G_{p,k},
\qquad
\frac{\partial \omega_k^{\text{vol}}}{\partial \ell_{k}}
\;=\; 2\sqrt{2\pi}\,\kappa_k\,G_{p,k}.
\label{eq:grad}
\end{equation}
These are partial derivatives of optical mass, holding the other ray-profile
quantities fixed; they are not the complete derivative of a VFOM coefficient.
For example, the Gaussian envelope also contributes
\begin{equation}
\frac{\partial\Lambda_{m,k}}{\partial\ell_k}
=-4\pi^2m^2\nu^2\ell_k\Lambda_{m,k},\qquad
\frac{\partial\Lambda_{m,k}}{\partial\nu}
=-4\pi^2m^2\nu\ell_k^2\Lambda_{m,k}.
\label{eq:envelope_grad}
\end{equation}
The chain rule also includes the phase and ray-profile peak. Equation~\ref{eq:reparam_grad}
links extinction to opacity and scale, so VFOM supervision during shadow-aware
refinement can update geometry even though Gaussian colors are frozen.

\subsection{Training Protocol}
\label{app:settings}

 {The training configuration uses \texttt{iteration=20000}; in the
optional gaming setting, Stage~1 takes approximately 30~min for fitting geometry
and color, and Stage~2 takes approximately 4~h~30~min for shadow-aware refinement.
Additional JSON configurations will accompany the code and datasets, subject to
internal review and approval.}

\paragraph{Shadow-free training.}
 {In the optional gaming setting,} shadow-free training fits shadow-free multi-view
images with the light-side shadow branch disabled ($\hat T=1$). All parameters
are optimized, including colors, opacity, geometry and dynamic motion.
Camera-side Beer--Lambert volumetric compositing remains active.

\paragraph{Shadow-aware refinement.}
We remove dark-colored Gaussians, freeze the retained Gaussian colors, and
fit shadowed images with VFOM enabled. All non-color parameters remain
trainable; in particular, extinction can change through both opacity and scale.
 {Unless otherwise stated, we use} VFOM with $K=7$ (15 Fourier coefficients per
light pixel) and a light-map resolution matching the training images.
 {The FOM and VFOM reconstruction variants in Section~\ref{sec:ablation_explosion}
use $K=3$; Appendix~\ref{sec:fourier_accuracy} compares $K=3,7,11$.}
Section~\ref{sec:relighting} compares the reconstruction after
shadow-free training with the result after shadow-aware refinement, using
the same VFOM renderer for both at test time.

\paragraph{Losses.}
Both stages use the same image-loss form and geometric regularization.
Following Spacetime Gaussian Feature Splatting~\citep{li2024spacetime},
\begin{equation}
\begin{aligned}
\mathcal L_{\mathrm{img}}&=(1-\lambda_{\mathrm{ssim}})
\mathcal L_1+\lambda_{\mathrm{ssim}}\mathcal L_{\mathrm{DSSIM}},\\
\mathcal L_1&=\operatorname{mean}|I_{\mathrm{pred}}-I_{\mathrm{ref}}|,\\
\mathcal L_{\mathrm{DSSIM}}&=1-\operatorname{SSIM}(I_{\mathrm{pred}},I_{\mathrm{ref}}).
\end{aligned}
\label{eq:image_loss}
\end{equation}
The dissimilarity term follows the reference implementation's $1-\mathrm{SSIM}$
convention, without an extra factor of one half; its default mixing weight is
$\lambda_{\mathrm{ssim}}=0.2$. Here $I_{\mathrm{ref}}$ is a shadow-free target
during shadow-free training and a shadowed target during shadow-aware
refinement. We add the anisotropic scale penalty of
FluidGS~\citep{xie2025fluid}:
\begin{equation}
\begin{aligned}
L&=\mathcal L_{\mathrm{img}}+\lambda_{\mathrm{aniso}}\mathcal L_{\mathrm{aniso}},\\
\mathcal L_{\mathrm{aniso}}&=\sum_k\bigl[(s_{x,k}-s_{y,k})^2
+(s_{y,k}-s_{z,k})^2+(s_{x,k}-s_{z,k})^2\bigr].
\end{aligned}
\label{eq:aniso}
\end{equation}
Shadow supervision is supplied through image reconstruction, not an additional
shadow-map loss.


\paragraph{Early termination.}
Let $\tau_{\rm cut}$ denote the threshold on accumulated physical optical
thickness. Its equivalent Fourier-weight threshold is $2\tau_{\rm cut}$ and
its transmittance threshold is $e^{-\tau_{\rm cut}}$, with no additional depth
scale factor.

\section{Extended Relighting Comparison}
\label{app:relighting_details}

\begin{figure}[!htb]
\centering
\includegraphics[width=\linewidth]{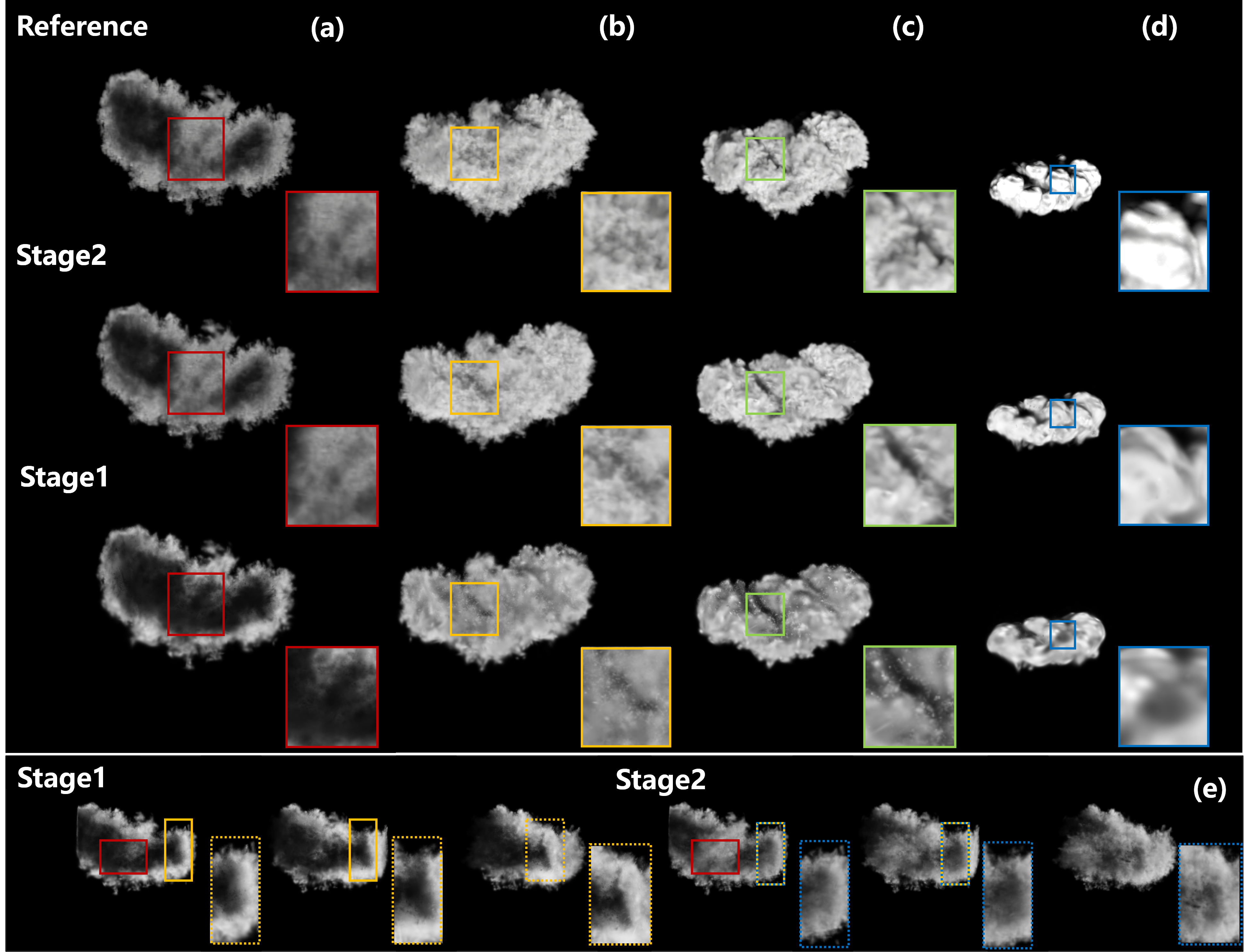}
\caption{Full relighting comparison after shadow-free training and shadow-aware
refinement, with ground truth: (a) back-lit frame 150; (b--d) light-facing
frames 120, 80 and 30; (e) shadow transitions under rotating directional illumination.}
\label{fig:relight_full}
\end{figure}

Figure~\ref{fig:relight_full} provides the full comparison of shadow-free
training, shadow-aware refinement and ground truth summarized in
Figure~\ref{fig:relight}. Panels (a) and (b) correspond to the main figure's
panels (a) and (b): the back-lit view at frame 150 and the light-facing view
at frame 120, respectively. Panels (c) and (d) add light-facing views at
frames 80 and 30. Panel (e) corresponds to the main figure's panel (c),
showing shadow transitions under rotating illumination. Both reconstructions
use the same renderer at matched views, times and light directions.

Table~\ref{tab:relighting_quality_full} lists the per-panel evaluation entries
for Figure~\ref{fig:relight_full}(a--d). Rows (a) and (b) reproduce
Table~\ref{tab:relighting_quality}; rows (c) and (d) report the additional
frames. The rotating-light comparison in panel (e) is qualitative.

\begin{table}[!htbp]
\centering
\caption{Extended relighting quality after shadow-free training and shadow-aware
refinement for Figure~\ref{fig:relight_full}(a--d). Rows (a, b) match the main-text results.}
\label{tab:relighting_quality_full}
\small
\begin{tabular}{l ccc ccc}
\toprule
& \multicolumn{3}{c}{\shortstack{Shadow-free\\training}} & \multicolumn{3}{c}{\shortstack{Shadow-aware\\refinement}} \\
\cmidrule(lr){2-4} \cmidrule(lr){5-7}
Panel & PSNR$\uparrow$ & SSIM$\uparrow$ & LPIPS$\downarrow$
& PSNR$\uparrow$ & SSIM$\uparrow$ & LPIPS$\downarrow$ \\
\midrule
(a) Back-lit side  & 24.60 & 0.9493 & 0.0135 & \textbf{27.74} & 0.9498 & 0.0535 \\
(b) Light-facing  & 25.71 & 0.9820 & 0.0051 & \textbf{28.20} & 0.9716 & 0.0073 \\
(c) Light-facing, frame~80 & 24.02 & 0.8831 & 0.0791 & \textbf{25.17} & 0.8847 & 0.0604 \\
(d) Light-facing, frame~30 & 23.83 & 0.9514 & 0.0420 & \textbf{25.38} & 0.9552 & 0.0323 \\
\bottomrule
\end{tabular}
\end{table}

\subsection{ {Colored and Sampled Illumination}}
\label{app:colored_lighting}

\begin{figure}[!htbp]
\centering
\IfFileExists{figures/Explosion_Colored_3pic.png}{%
\includegraphics[width=\linewidth]{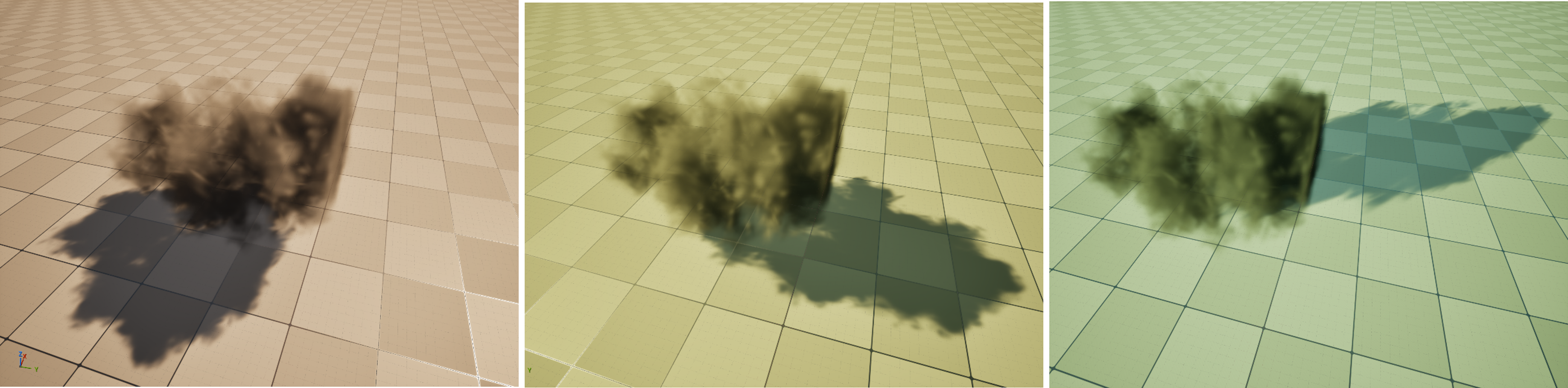}%
}{%
\fbox{\begin{minipage}{\dimexpr\linewidth-2\fboxsep-2\fboxrule\relax}
\centering {\texttt{\detokenize{Explosion_Colored_3pic.png}}\\[5pt]
Explosion under three colored directional-light settings.}
\end{minipage}}%
}
\caption{ {Colored-light rendering of the same fitted Explosion asset in
UE~5.8 under three light-color settings, without refitting.}}
\label{fig:supp_colored}
\end{figure}

 {For a colored directional light, we apply its RGB weights to the final
shadowed output: $C_{\mathrm{colored}}(\mathbf{p}) =
\mathbf{w}_{\mathrm{light}} \odot C(\mathbf{p})$, where $\odot$ denotes
channel-wise multiplication. Figure~\ref{fig:supp_colored} shows the same fitted
Explosion asset under three colored directional-light settings without
refitting, supplementing Section~\ref{sec:interaction}. In an additional UE
experiment, we add light shading by heuristically sampling and accumulating
direct and indirect illumination, using Lumen irradiance for GI.
Figure~\ref{fig:interaction_gi} shows visually plausible results with local
colored lights and GI, demonstrating the potential for richer lighting
applications. Similarly, environment lighting could be approximated by
sampling an environment map and accumulating weighted point-light
contributions. Meanwhile, multiple directional lights could be handled by
computing a separate VFOM shadow map for each light and summing the shadowed
contributions.}

\clearpage
\begingroup
\setcounter{figure}{0}
\setcounter{table}{0}
\setcounter{equation}{0}
\renewcommand{\thefigure}{S\arabic{figure}}
\renewcommand{\thetable}{S\arabic{table}}
\renewcommand{\theequation}{S\arabic{equation}}
\renewcommand{\theHfigure}{supplementary.\arabic{figure}}
\renewcommand{\theHtable}{supplementary.\arabic{table}}
\renewcommand{\theHequation}{supplementary.\arabic{equation}}

\end{document}

%% file: math_commands.tex
\usepackage{amsmath,amsfonts,bm}

\def\eqref#1{equation~\ref{#1}}

\def\1{\bm{1}}

\def\vmu{{\bm{\mu}}}

\def\vp{{\bm{p}}}

\def\vr{{\bm{r}}}

\def\vx{{\bm{x}}}

\DeclareMathAlphabet{\mathsfit}{\encodingdefault}{\sfdefault}{m}{sl}
\SetMathAlphabet{\mathsfit}{bold}{\encodingdefault}{\sfdefault}{bx}{n}

